\documentclass[twoside,11pt]{article}
\usepackage{jmlr2e}
\usepackage{booktabs,multirow,xcolor,pifont}
\usepackage{tikz}
\definecolor{cOurs}{HTML}{1F77B4}\definecolor{cFineweb}{HTML}{2CA02C}   
\usepackage{lastpage}
\usepackage{placeins}   
\graphicspath{{figures/}}

\newif\ifanon \anonfalse   
\ifanon
  \newcommand{\src}[1]{}
  \newcommand{\authorsshort}{Anonymous}
\else
  \newcommand{\src}[1]{}   
  \newcommand{\authorsshort}{Lazzaroni, Moluga and Lasser}
  \newcommand{\authorsfull}{Ruggero Marino Lazzaroni, Olaniyi Moluga and Jana Lasser}
\fi
\newif\ifurlsfinal \urlsfinaltrue
\newcommand{\placeholderurl}[1]{\ifurlsfinal #1\else{\color{red}#1 [link to confirm]}\fi}
\newcommand{\codeurl}{\ifanon\url{https://anonymous.4open.science/r/naijaweb-release-34B2}\else\placeholderurl{\url{https://github.com/ruggsea/naijaweb-release}}\fi}
\newcommand{\dataurl}{\ifanon released on acceptance\else\placeholderurl{\url{https://huggingface.co/datasets/idealab-cs2/naijaweb}}\fi}
\newcommand{\clsurl}{\ifanon link withheld for review\else\url{https://huggingface.co/lanretto/naijaweb-quality-classifier}\fi}
\newcommand{\datalicence}{Open Data Commons Attribution License (ODC-By) v1.0}   

\newcommand{\corpusname}{NaijaWeb}   
\newcommand{\NigeriaPopM}{237.5 million}   
\newcommand{\ModelParamsM}{134.1M}   

\newcommand{\ClsTestRunAcc}{81.1\%}
\newcommand{\ClsTestRunAccHau}{86.7\%}
\newcommand{\ClsTestRunAccIbo}{65.0\%}
\newcommand{\ClsTestRunAccYor}{91.7\%}
\newcommand{\ClsTestRunKeepAll}{61.7\%}
\newcommand{\ClsTestRunPrec}{76.9\%}
\newcommand{\ClsTestRunRec}{99.1\%}

\newcommand{\DedupAblAcrossTen}{1.2871}

\newcommand{\DedupAblNoneTen}{1.3927}
\newcommand{\DedupAblTokens}{404{,}726{,}188}

\newcommand{\DedupAblWithinTen}{1.3880}

\newcommand{\FoldInClassifierDocs}{5{,}555}

\newcommand{\FoldInDocs}{336{,}298}
\newcommand{\FoldInHeldoutDocs}{793}
\newcommand{\FoldInNearDupDocs}{5{,}153}

\newcommand{\FunnelClassifierRemovedDocs}{189{,}819}
\newcommand{\FunnelDedupRemovedDocs}{792{,}777}
\newcommand{\FunnelFilterKeptDocs}{1{,}453{,}761}
\newcommand{\FunnelFilterKeptTokensM}{1{,}354.1M}
\newcommand{\FunnelFilterRemovedDocs}{2{,}645{,}759}
\newcommand{\FunnelMergeRemovedDocs}{9{,}774}

\newcommand{\FunnelRawDocs}{4{,}099{,}520}
\newcommand{\FunnelRawTokensM}{7{,}459.0M}
\newcommand{\FunnelRecrawlDocs}{58{,}628}
\newcommand{\FunnelUniqueDocs}{660{,}984}
\newcommand{\FunnelUniqueTokensM}{525.0M}

\newcommand{\NineBestSetsTieTen}{6}
\newcommand{\NineBestSetsWinTen}{6}

\newcommand{\NineBudget}{237{,}850{,}818}

\newcommand{\NineLossTen}{3}

\newcommand{\NineMeanClsOne}{1.4359}
\newcommand{\NineMeanClsTen}{1.3619}
\newcommand{\NineMeanRandomOne}{1.4586}
\newcommand{\NineMeanRandomTen}{1.3666}

\newcommand{\NineTieTen}{4}

\newcommand{\NineWinOne}{9}
\newcommand{\NineWinTen}{5}

\newcommand{\PipeHFw}{0.328}
\newcommand{\PipeHKept}{1.418}
\newcommand{\PipeHPool}{1.021}
\newcommand{\PipeHRaw}{4.000}
\newcommand{\PipeHRc}{0.057}
\newcommand{\PipeHRel}{0.836}
\newcommand{\PipeHUniq}{0.645}

\newcommand{\RecipeDocs}{856{,}317}

\newcommand{\RecipeFoldDocs}{324{,}797}

\newcommand{\RecipeFoldSharePct}{28.2\%}
\newcommand{\RecipeFoldTokensM}{148.9M}

\newcommand{\RecipeRecrawlDocs}{54{,}469}

\newcommand{\RecipeRecrawlTokensM}{21.5M}
\newcommand{\RecipeSites}{4{,}258}
\newcommand{\RecipeTokens}{527{,}407{,}677}

\newcommand{\RecipeTokensM}{527.4M}

\newcommand{\TwelveBudget}{290{,}447{,}647}

\newcommand{\TwelveBytesPerTokenRange}{3.44--4.19}

\newcommand{\TwelveFwBestSetsWinTen}{12}
\newcommand{\TwelveFwBestStepOtherTen}{23{,}170}
\newcommand{\TwelveFwBestStepTen}{32{,}768}

\newcommand{\TwelveIboTopShareOurs}{53.9\%}

\newcommand{\TwelveMadladBytesDeficit}{16.4\%}

\newcommand{\TwelveMadladCleanBestSetsTieTen}{1}
\newcommand{\TwelveMadladCleanBestSetsWinTen}{11}

\newcommand{\TwelveMeanOursOne}{1.3980}

\newcommand{\TwelveMeanWuraOne}{1.3954}

\newcommand{\TwelveOverlapTotal}{23.5\%}

\newcommand{\TwelveShareMadladIbo}{37.9\%}

\newcommand{\TwelveTenEvalsShown}{4}

\newcommand{\TwelveWuraBestSetsLossTen}{3}
\newcommand{\TwelveWuraBestSetsTieTen}{1}
\newcommand{\TwelveWuraBestSetsWinTen}{8}

\newcommand{\proceedingsline}{Proceedings of 2026 AI for African Languages Conference. PMLR 2026.}
\makeatletter
\def\ps@jmlrtps{\let\@mkboth\@gobbletwo
  \def\@oddhead{}\def\@evenhead{}\def\@evenfoot{}%
  \def\@oddfoot{\parbox[t]{\textwidth}{\raggedright\scriptsize \ifanon\else\copyright 2026 \authorsfull.\\[2pt]
    License: CC-BY 4.0, see \url{https://creativecommons.org/licenses/by/4.0/}.\\[2pt]\fi \proceedingsline\hfill}}}
\makeatother
\ShortHeadings{\corpusname: web text for Hausa, Igbo and Yor\`ub\'a}{\authorsshort}
\firstpageno{1}

\begin{document}

\title{\corpusname: Advancing Pretraining for Low-Resource Nigerian Languages with a Quality-Filtered Web Corpus\thanks{The corpus is available at \dataurl; the code at \codeurl.}}
\author{\ifanon\name Anonymous authors\else
  \name Ruggero Marino Lazzaroni \email ruggero.lazzaroni@uni-graz.at \\ \addr University of Graz, Graz, Austria
  \AND
  \name Olaniyi Moluga \email olaniyi.moluga@uni-graz.at \\ \addr University of Graz, Graz, Austria
  \AND
  \name Jana Lasser \email jana.lasser@uni-graz.at \\ \addr University of Graz, Graz, Austria\fi}
\makeatletter\def\@starteditor{}\makeatother\editor{}
\maketitle\thispagestyle{jmlrtps}

\begin{abstract}%
To advance pretraining for low-resource languages, we construct \corpusname{}, a filtered and cleaned corpus of \RecipeTokensM{} tokens (\RecipeDocs{} documents) in Hausa, Igbo and Yorùbá. We process Common Crawl snapshots from 2024 to 2026, filter and deduplicate them, and remove machine-translated localisation sites, which we screen manually. Next, we recruit native-speaker annotators to label documents as keep or drop, and train a classifier on these labels to select high-quality documents. To test this selection, we pretrain a small language model on it and on a random sample of the same size from the deduplicated pool, and compare the loss on held-out sets in the three languages: our selection has lower loss after one epoch and is on par after ten. We then expand the corpus by adding a re-crawl of news and community sites and the FineWeb-2 documents in these languages, from crawls up to 2024, that are not already in our pool, and pass all of them through the classifier. In our evaluation, where a \ModelParamsM{}-parameter model is pretrained for ten epochs on each corpus, holding the token budget constant, \corpusname{} reaches the lowest mean held-out loss of the six corpora, ahead of WURA, FineWeb-2, MADLAD-400 (noisy and clean) and HPLT 2.0. By token count, it is also the largest in total of the filtered corpora we compare.

\end{abstract}


\section{Introduction}
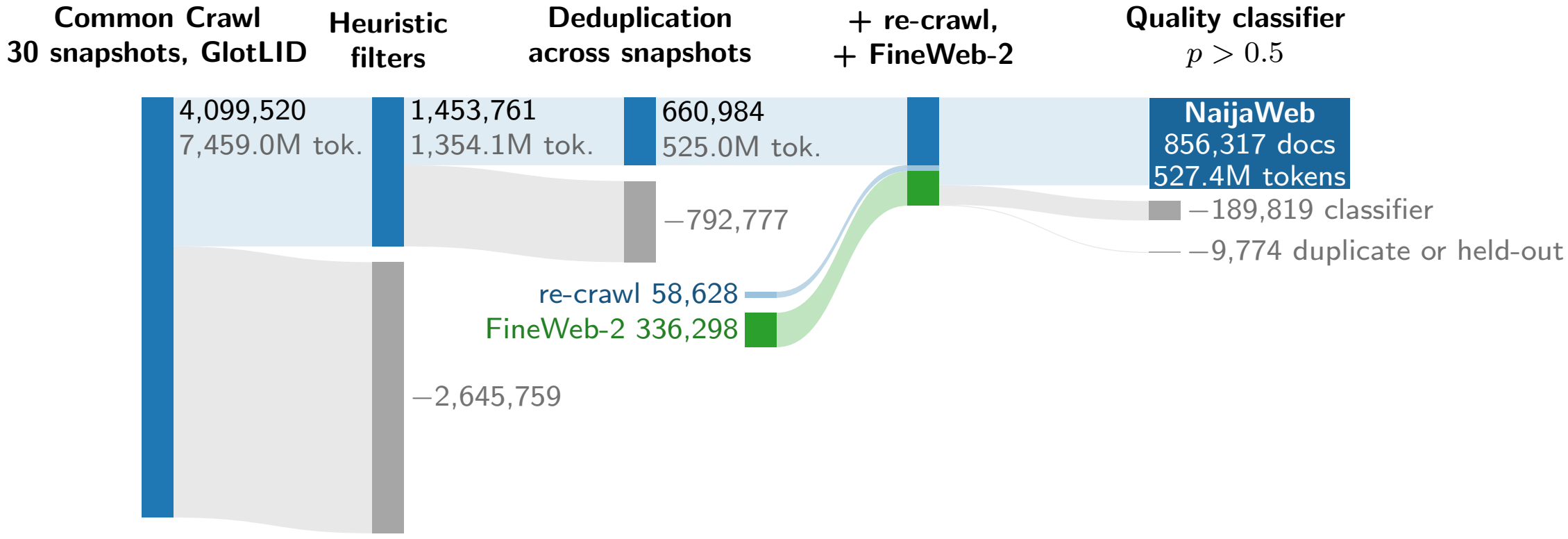
\begin{figure}[t]
\centering
\begin{tikzpicture}[x=1cm, y=1cm, font=\sffamily\scriptsize,
  kept/.style={fill=cOurs, draw=none}, gone/.style={fill=black!35, draw=none},
  keptflow/.style={fill=cOurs!14, draw=none}, goneflow/.style={fill=black!9, draw=none},
  stage/.style={align=center, font=\sffamily\scriptsize\bfseries, anchor=south},
  num/.style={anchor=west, inner sep=1.5pt}, rem/.style={anchor=west, inner sep=1.5pt, text=black!55}]
\def\w{0.3} \def\g{0.15}
\def\xa{0} \def\xb{2.2} \def\xc{4.6} \def\xd{7.3} \def\xe{9.6} \def\xs{5.75}
\pgfmathsetmacro\Hd{\PipeHUniq+\PipeHRc+\PipeHFw}
\def\flow#1#2#3#4#5#6#7{\fill[#7] (#1,#3) .. controls ({(#1+#2)/2},#3) and ({(#1+#2)/2},#5) .. (#2,#5)
  -- (#2,#6) .. controls ({(#1+#2)/2},#6) and ({(#1+#2)/2},#4) .. (#1,#4) -- cycle;}
\node[stage] at (\xa+\w/2, 0.15) {Common Crawl\\30 snapshots, GlotLID};
\node[stage] at (\xb+\w/2, 0.15) {Heuristic\\filters};
\node[stage] at (\xc+\w/2, 0.15) {Deduplication\\across snapshots};
\node[stage] at (\xd+\w/2, 0.15) {+ re-crawl,\\+ FineWeb-2};
\node[stage] at (\xe+0.825, 0.15) {Quality classifier\\$p>0.5$};
\flow{\xa+\w}{\xb}{0}{-\PipeHKept}{0}{-\PipeHKept}{keptflow}
\flow{\xa+\w}{\xb}{-\PipeHKept}{-\PipeHRaw}{-\PipeHKept-\g}{-\PipeHRaw-\g}{goneflow}
\flow{\xb+\w}{\xc}{0}{-\PipeHUniq}{0}{-\PipeHUniq}{keptflow}
\flow{\xb+\w}{\xc}{-\PipeHUniq}{-\PipeHKept}{-\PipeHUniq-\g}{-\PipeHKept-\g}{goneflow}
\flow{\xc+\w}{\xd}{0}{-\PipeHUniq}{0}{-\PipeHUniq}{keptflow}
\flow{\xs+\w}{\xd}{-1.85}{-1.85-\PipeHRc}{-\PipeHUniq}{-\PipeHUniq-\PipeHRc}{fill=cOurs!30}
\flow{\xs+\w}{\xd}{-2.05}{-2.05-\PipeHFw}{-\PipeHUniq-\PipeHRc}{-\Hd}{fill=cFineweb!30}
\flow{\xd+\w}{\xe}{0}{-\PipeHRel}{0}{-\PipeHRel}{keptflow}
\flow{\xd+\w}{\xe}{-\PipeHRel}{-\PipeHPool}{-\PipeHRel-\g}{-\PipeHPool-\g}{goneflow}
\flow{\xd+\w}{\xe}{-\PipeHPool}{-\Hd}{-\PipeHPool-3*\g}{-\Hd-3*\g}{goneflow}
\fill[kept] (\xa,0) rectangle (\xa+\w,-\PipeHRaw);
\node[num, align=left] at (\xa+\w,-0.3) {\FunnelRawDocs\\{\color{black!60}\FunnelRawTokensM{} tok.}};
\fill[kept] (\xb,0) rectangle (\xb+\w,-\PipeHKept);
\fill[gone] (\xb,-\PipeHKept-\g) rectangle (\xb+\w,-\PipeHRaw-\g);
\node[num, align=left] at (\xb+\w,-0.3) {\FunnelFilterKeptDocs\\{\color{black!60}\FunnelFilterKeptTokensM{} tok.}};
\node[rem] at (\xb+\w,{-(\PipeHKept+\PipeHRaw)/2-\g}) {$-$\FunnelFilterRemovedDocs};
\fill[kept] (\xc,0) rectangle (\xc+\w,-\PipeHUniq);
\fill[gone] (\xc,-\PipeHUniq-\g) rectangle (\xc+\w,-\PipeHKept-\g);
\node[num, align=left] at (\xc+\w,-0.3) {\FunnelUniqueDocs\\{\color{black!60}\FunnelUniqueTokensM{} tok.}};
\node[rem] at (\xc+\w,{-(\PipeHUniq+\PipeHKept)/2-\g}) {$-$\FunnelDedupRemovedDocs};
\fill[fill=cOurs!45] (\xs,-1.85) rectangle (\xs+\w,-1.85-\PipeHRc);
\fill[fill=cFineweb] (\xs,-2.05) rectangle (\xs+\w,-2.05-\PipeHFw);
\node[anchor=east, inner sep=1.5pt, text=cOurs!70!black] at (\xs,{-1.85-\PipeHRc/2}) {re-crawl \FunnelRecrawlDocs};
\node[anchor=east, inner sep=1.5pt, text=cFineweb!80!black] at (\xs,{-2.05-\PipeHFw/2}) {FineWeb-2 \FoldInDocs};
\fill[kept] (\xd,0) rectangle (\xd+\w,-\PipeHUniq);
\fill[fill=cOurs!45] (\xd,-\PipeHUniq) rectangle (\xd+\w,-\PipeHUniq-\PipeHRc);
\fill[fill=cFineweb] (\xd,-\PipeHUniq-\PipeHRc) rectangle (\xd+\w,-\Hd);
\fill[gone] (\xe,-\PipeHRel-\g) rectangle (\xe+\w,-\PipeHPool-\g);
\node[rem] at (\xe+\w,{-(\PipeHRel+\PipeHPool)/2-\g}) {$-$\FunnelClassifierRemovedDocs{} classifier};
\fill[gone] (\xe,-\PipeHPool-3*\g) rectangle (\xe+\w,-\Hd-3*\g);
\node[rem] at (\xe+\w,{-(\PipeHPool+\Hd)/2-3*\g}) {$-$\FunnelMergeRemovedDocs{} duplicate or held-out};
\node[fill=cOurs!85!black, text=white, minimum width=1.65cm, minimum height=\PipeHRel cm, anchor=north west, align=center,
      font=\sffamily\scriptsize\bfseries, inner sep=1pt] at (\xe,0) {\corpusname\\[-1pt]{\mdseries\RecipeDocs{} docs}\\[-1pt]{\mdseries\RecipeTokensM{} tokens}};
\end{tikzpicture}
\caption{\textbf{The \corpusname{} pipeline.} Documents (and tokens, ``tok.'') kept after each stage, with bar and ribbon heights to scale; grey: documents removed by the stage. Before the classifier, re-crawled and FineWeb-2 documents that are near-duplicates of documents in our pool, or that overlap the held-out sets (our 12 evaluation sets, Section~\ref{sec:ablation}), are removed. Per-language counts are in Table~\ref{tab:funnel}.}
\label{fig:pipeline}
\end{figure}

Nigeria has a population of \NigeriaPopM{} \citep{worldbank2025population}, the largest in Africa. English is the official language and is widely used, but many people speak other languages. The three largest by number of speakers are Hausa, Yor\`ub\'a and Igbo, each spoken by tens of millions of people \citep{eberhard2024ethnologue}. Despite this, all three are low-resource languages for language technology \citep{joshi2020state}: there is little clean web text in them, which limits the language models that can be trained for them.

Several resources already cover these languages. WURA covers 16 African languages \citep{oladipo2023wura}, and the multilingual corpora FineWeb-2 \citep{penedo2025fineweb2}, MADLAD-400 \citep{kudugunta2023madlad} and HPLT 2.0 \citep{burchell2025hplt} include Hausa, Igbo and Yor\`ub\'a.

These resources have limitations. Audits of web-crawled multilingual corpora find that quality problems are most common in low-resource languages \citep{kreutzer2022quality}. FineWeb-2 builds a massively multilingual pipeline that processes over a thousand languages at the same time. It adapts its filtering thresholds automatically from each language's statistics, but it does not perform filtering designed for any specific language, and its authors note that pipelines hand-designed by language experts can still outperform it \citep{penedo2025fineweb2}. In particular, a pipeline without language-specific filtering can miss machine-translated localisation sites, such as foreign websites that serve translated pages under language paths (\texttt{/ha/}, \texttt{/ig/}, \texttt{/yo/}) through translation plugins. A large fraction of the web text in lower-resource languages is machine-translated, and rules that target common translation plugins remove most of it from scraped parallel data \citep{thompson2024shocking}.

In this work we build a new corpus to address these limitations. \corpusname{} is a corpus of Hausa, Igbo and Yor\`ub\'a web text, built to support the pretraining of language models in these languages.

Our contributions are:
\begin{itemize}
\item a filtering pipeline for Hausa, Igbo and Yor\`ub\'a web text, which processes Common Crawl, adds a re-crawl of news and community sites and the FineWeb-2 documents we did not already have, and removes machine-translated localisation sites and Wikipedia infrastructure pages (Figure~\ref{fig:pipeline});
\item a quality classifier trained on labels from native speakers, which we release;
\item the corpus itself, \corpusname{};
\item a comparison of \corpusname{} with five other corpora (WURA, FineWeb-2, MADLAD-400 noisy and clean, and HPLT 2.0) at the same token budget, in which \corpusname{} has the lowest mean held-out loss after ten epochs.
\end{itemize}

\section{Background}\label{sec:background}
Recent progress in natural language processing rests on large-scale pretraining on web-crawled text, but this progress has been uneven across languages. High-resource languages benefit from carefully curated, high-volume corpora, while African languages, including Hausa, Igbo and Yor\`ub\'a, remain underrepresented in the data used to pretrain language models. In addition, where these languages do appear in large multilingual web crawls, the text is often of poor quality. \citet{kreutzer2022quality} manually audited 205 language-specific corpora from five web-mined datasets (CCAligned, ParaCrawl, WikiMatrix, OSCAR and mC4) and found systematic issues in the lower-resource corpora: 15 of the 205 contained not a single correct sentence, 87 had less than half usable data, and many were mislabelled or used nonstandard language codes. In mC4, sentences in the wrong language made up 15.98\% and non-linguistic content 11.40\% of the audited sentences, averaged over languages; in the Igbo sample, 44\% of the sentences were non-linguistic.

Several lines of work have addressed data quality for African languages. WURA \citep{oladipo2023wura} covers 16 African languages: it applies a three-level heuristic filter (website, document and passage) to the websites underlying mC4, re-crawls those sites, and adds existing resources such as Wikipedia. T5 models pretrained on WURA outperform mT5, roughly doubling its cross-lingual question-answering scores. \citet{abdulmumin2022grains} took a model-based approach for machine translation. They trained binary sentence-pair classifiers, among them one fine-tuned from AfroXLMR, to separate gold-standard parallel sentences from automatically mined pairs with low alignment scores, and found that training on the clean data together with the classifier-filtered data outperformed training on the clean data alone, the filtered data alone, or the original noisy mix.

At larger scale, FineWeb-2 \citep{penedo2025fineweb2} adapts its filtering thresholds and language-identification cutoffs to each language from that language's own statistics, rather than reusing values tuned for English. It also notes that low-resource languages suffer from low language-identification precision, so that their corpora can be dominated by false positives from a closely related high-resource language, and it adds precision filters for this case. Its design choices were tuned on nine languages, none of them Hausa, Igbo or Yor\`ub\'a. For quality classifiers, \citet{turki2026crosslingual} find that a classifier trained on pooled data from many languages matches or exceeds per-language classifiers on French, Spanish, Arabic and Chinese; we likewise train a single classifier for our three languages, on labels from native speakers.

To our knowledge, no prior corpus applies a quality classifier trained on human judgements to Common Crawl text in Hausa, Igbo and Yor\`ub\'a. We therefore build such a corpus (Section~\ref{sec:construction}) and compare the text our classifier keeps against a random sample of the same size by pretraining loss.

\section{Corpus construction}\label{sec:construction}

We start our pipeline by downloading the 30 most recent Common Crawl snapshots, from CC-MAIN-2026-34 back to CC-MAIN-2024-10, and reading every extracted plain-text (WET) file of Common Crawl. To perform language identification, we employ GlotLID \citep{kargaran2023glotlid}, a language identifier built for low-resource languages, which reports F1 scores of 0.95 for Hausa, 1.00 for Igbo and 0.99 for Yor\`ub\'a on FLORES-200 \citep[Appendix]{kargaran2023glotlid}. To cast a wide net, we keep a low threshold of 0.3 on the probability that GlotLID gives to Hausa, Igbo or Yor\`ub\'a for treating a document as a candidate in one of the three languages, as we apply our own filtering later. This yields \FunnelRawDocs{} pages, totalling \FunnelRawTokensM{} (million) tokens, counted, like every token count in this paper, with our own byte-level BPE tokenizer of 32,000 entries (Appendix~\ref{sec:training}) (Figure~\ref{fig:pipeline}; per language and step in Table~\ref{tab:funnel}, Appendix~\ref{app:corpus}). For these pages, we keep the text as extracted in the WET files.

Next, we apply heuristic filters. We identify and remove boilerplate lines that repeat on three or more pages of the same host, and we apply the quality rules (limits on document length, mean word length and the share of symbols, bullet lines, ellipsis lines and words without a letter) and the repetition rules (limits on duplicated lines and paragraphs and on repeated word groups) of Gopher \citep{rae2021gopher}, without its English stop-word rule. To eliminate machine-translated content at the source, we manually review the list of top websites and remove those that only serve machine translation: foreign shops and tools that publish translated copies of their pages under a language subdomain (\texttt{ha.}, \texttt{ig.}, \texttt{yo.}) or a language path (\texttt{/ha/}, \texttt{/ig/}, \texttt{/yo/}) through translation plugins. A manually screened keep list protects real publishers that use the same URL patterns.

We also remove Wikipedia infrastructure pages (special, user, talk, template, category, file and edit pages, recognised by their URL), and we apply WURA's stop-word rule, which drops documents with fewer than five stop words \citep{oladipo2023wura}. The rules are checked in a fixed order: Wikipedia infrastructure pages, machine-translation sites, then the Gopher rules and the stop-word rule. In Table~\ref{tab:funnel}, a document that fails several rules is counted as removed by the first rule it fails, so the counts per rule add up to the documents removed. After all the filtering, \FunnelFilterKeptDocs{} documents remain, totalling \FunnelFilterKeptTokensM{} tokens. Additionally, we did not ablate these rules or the other rule filters.

After filtering, we deduplicate with MinHash \citep{broder1997resemblance}, using the parameters of FineWeb \citep{penedo2024fineweb}: word 5-grams and 112 hashes in 14 bands of 8. Two documents count as duplicates when all 8 hashes of at least one band agree, which happens when they share most of their word 5-grams, and we keep one document of each group of duplicates. We deduplicate within each snapshot and then across all 30 snapshots, a choice we test in Section~\ref{sec:ablation}. We call the result our Common Crawl pool (\FunnelUniqueDocs{} documents, \FunnelUniqueTokensM{} tokens).

To expand the corpus, we crawl a manually selected list of news and community websites ourselves (we call this the re-crawl), obeying each site's robots.txt and making at most one request per second per site. We then clean the fetched pages with trafilatura \citep{barbaresi2021trafilatura}, a standard extraction tool in pretraining pipelines such as FineWeb \citep{penedo2024fineweb}. While crawling, we skip the hosts we marked as machine-translation sites and the URLs that match our Wikipedia-infrastructure and machine-translation subdomain rules, and we keep a page only if its text has at least 200 characters and GlotLID gives one of the three languages a probability of at least 0.3; we do not apply the Gopher and stop-word rules to the re-crawl. We drop re-crawled pages that are already in our Common Crawl pool, exact repeats within a site, garbled and banner-only pages, near duplicates within the re-crawl, and listing pages (index and tag URLs). The re-crawl contributes \RecipeRecrawlDocs{} documents (of \FunnelRecrawlDocs{} before the held-out overlap and classifier steps) and \RecipeRecrawlTokensM{} tokens to the release; a list of its hosts can be found in Appendix~\ref{app:recrawl}.

We also incorporate the Hausa, Igbo and Yor\`ub\'a documents of FineWeb-2 \citep{penedo2025fineweb2}, which come from Common Crawl snapshots from 2013 up to 2024 and so extend our coverage of Common Crawl back to 2013. The FineWeb-2 documents first go through our boilerplate removal, rule filters and language identification, and are deduplicated among themselves with MinHash. A document is then dropped when its URL is already in our Common Crawl pool or when it is a MinHash near-duplicate of a document of that pool. This leaves \FoldInDocs{} documents (Table~\ref{tab:funnel}). Of these, \FoldInNearDupDocs{} are then removed because they are near-duplicates of a document of the pool or of the re-crawl, \FoldInHeldoutDocs{} because they overlap a held-out evaluation set (Section~\ref{sec:ablation}) and \FoldInClassifierDocs{} by the classifier, so that \RecipeFoldDocs{} (\RecipeFoldTokensM{} tokens) are kept for the release.

Finally, we pass all documents through our quality classifier (Section~\ref{sec:classifier}) and retain those whose probability of being in the correct language and of good quality is above 0.5, with no limit on the share of one site or one language. The released corpus has \RecipeDocs{} documents and \RecipeTokens{} tokens from \RecipeSites{} sites (Table~\ref{tab:corpus}, Appendix~\ref{app:corpus}); Table~\ref{tab:sources} lists its top domains. Corpora for low-resource languages are often dominated by Bible and Wikipedia text \citep{kudugunta2023madlad,burchell2025hplt}; following FineWeb-2, which measures these shares by domain \citep{penedo2025fineweb2}, we report them for our corpus and for the other corpora in Table~\ref{tab:profile}.

Table~\ref{tab:sizes} compares the size of \corpusname{}, in total and per language, against the other corpora. By token count, it is the largest in total of the filtered corpora. For a comparison of our processing steps with those of earlier corpora, see Appendix~\ref{app:steps}.

\begin{table}[t]
\centering\footnotesize
\resizebox{\linewidth}{!}{\begin{tabular}{llrrrr}
\toprule
 & & \multicolumn{4}{c}{million tokens, our tokenizer} \\
corpus & step & Hausa & Igbo & Yor\`ub\'a & total \\
\midrule
\corpusname{} (ours) & deduplicated, decontaminated & 524.3 & 99.2 & 81.7 & 705.2 \\
 & released: + our classifier $p>0.5$ & 395.4 & 79.4 & 52.6 & 527.4 \\
\midrule
WURA & as published & 203.7 & 49.7 & 50.2 & 303.6 \\
 & deduplicated, decontaminated & 193.3 & 48.0 & 49.1 & 290.4 \\
FineWeb-2 & as published & 324.5 & 96.3 & 79.2 & 500.0 \\
 & deduplicated, decontaminated & 318.6 & 95.0 & 78.2 & 491.9 \\
MADLAD-400 clean & as published & 149.2 & 73.0 & 72.3 & 294.6 \\
 & deduplicated, decontaminated & 148.0 & 72.3 & 72.1 & 292.4 \\
MADLAD-400 noisy & as published & 384.9 & 281.2 & 134.6 & 800.7 \\
 & deduplicated, decontaminated & 327.1 & 279.0 & 133.2 & 739.3 \\
HPLT 2.0 cleaned & as published & 209.7 & 61.9 & 73.0 & 344.6 \\
 & deduplicated, decontaminated & 174.1 & 55.0 & 63.5 & 292.6 \\
\bottomrule
\end{tabular}
}
\caption{Per-language size of the corpora, all counted in full in our tokenizer; ``deduplicated, decontaminated'' is the same MinHash deduplication
inside each corpus and the same decontamination (removal of documents that overlap our held-out evaluation sets, Section~\ref{sec:ablation}) for every row, ours included. ``Filtered'' releases: WURA, FineWeb-2, MADLAD-400 clean and HPLT 2.0 cleaned;
MADLAD-400 noisy is the unfiltered split. CC-100, CulturaX, mC4, OSCAR and Glot500 are not in the table, as they do not report comparable per-language counts for Hausa, Igbo and Yor\`ub\'a. \src{\texttt{corpus/corpus\_sizes.py}, \texttt{results/official/builds/\{corpus\_sizes,release\_sizes\}.log}}}
\label{tab:sizes}
\end{table}

\section{The quality classifier}\label{sec:classifier}

To label data for the classifier, we recruited three paid annotators per language, in person and online; each went through a training session for their language with one of the authors and passed a short tutorial quiz before labelling. Labelling took an annotator about half an hour on average, measured from the timestamps of the annotation tool and excluding pauses longer than ten minutes and the training session. The annotation tool and the split into training and test set are documented in our repository (\codeurl), while the codebook and a screenshot of the tool can be found in Appendix~\ref{app:codebook}.

We define the task as identifying, for each language, the documents that are both in the correct language and of good quality: annotators assign one of four labels (correct language and usable; correct language but bad quality, such as boilerplate or very wrongly spelled text; wrong language; not language), and we treat the first as keep. We ask for the language check because language identification is unreliable for low-resource languages \citep{kreutzer2022quality,penedo2025fineweb2}, and because we keep a low GlotLID threshold so as not to miss documents that an uncertain prediction would filter out.

All three annotators of a language label the same 60 documents, which form our test set (180 documents, majority label); on these, they agree on keep versus drop in 80.7\% of the pairs of labels. The training set holds 1,901 documents with one label each (770 Hausa, 438 Igbo and 693 Yor\`ub\'a), drawn at random from the Common Crawl documents of the language that nobody had labelled yet and each labelled by one of the three annotators, with every site that appears in the test set removed. 
We also collected labels from volunteers recruited online, on other documents from the same pool, but adding them to the training data did not improve the classifier on the test set, so we do not use them.

With these labels, we fine-tune AfroXLMR-base \citep{alabi2022afroxlmr} to separate clean documents in the correctly identified language from documents that are in the wrong language, of low quality or non-linguistic, reading the first 512 tokens of each document, for 5 epochs with a learning rate of $2\times10^{-5}$ and a batch size of 16. On the test set, the classifier's keep or drop decision matches the annotators' majority label for \ClsTestRunAcc{} of the documents (\ClsTestRunAccHau{} for Hausa, \ClsTestRunAccIbo{} for Igbo and \ClsTestRunAccYor{} for Yor\`ub\'a), against \ClsTestRunKeepAll{} for keeping every document. It keeps \ClsTestRunRec{} of the documents the annotators keep, and \ClsTestRunPrec{} of the documents it keeps are kept by the annotators, so its errors are mostly documents it keeps but the annotators drop. We release the classifier (\clsurl).

\section{Ablations}\label{sec:ablation}
We perform two ablations to guide design choices in the pipeline.

For the evaluation, we construct 12 held-out sets, four per language: exam questions from AfriMMLU \citep{adelani2025irokobench}, FLORES-200 \citep{nllb2022flores} through Belebele \citep{bandarkar2024belebele}, news from MasakhaNEWS \citep{adelani2023masakhanews} and Wikipedia (Table~\ref{tab:heldout}). To prevent contamination between the training data and the held-out sets, we remove every document that shares a 13-word sequence with a held-out set, and every Wikipedia article that is itself held out; the same rule applies to the released corpus and to every corpus we compare (Table~\ref{tab:overlap}). In every comparison we train the same \ModelParamsM{}-parameter model (Appendix~\ref{sec:training}; compute in Appendix~\ref{app:compute}) on each version, with several seeds, and compare the loss in bits per byte of text (lower is better; Appendix~\ref{sec:training}) on the held-out sets, in separate runs of 1 and of 10 epochs.

\begin{figure}[t]
\centering
\includegraphics[width=\linewidth]{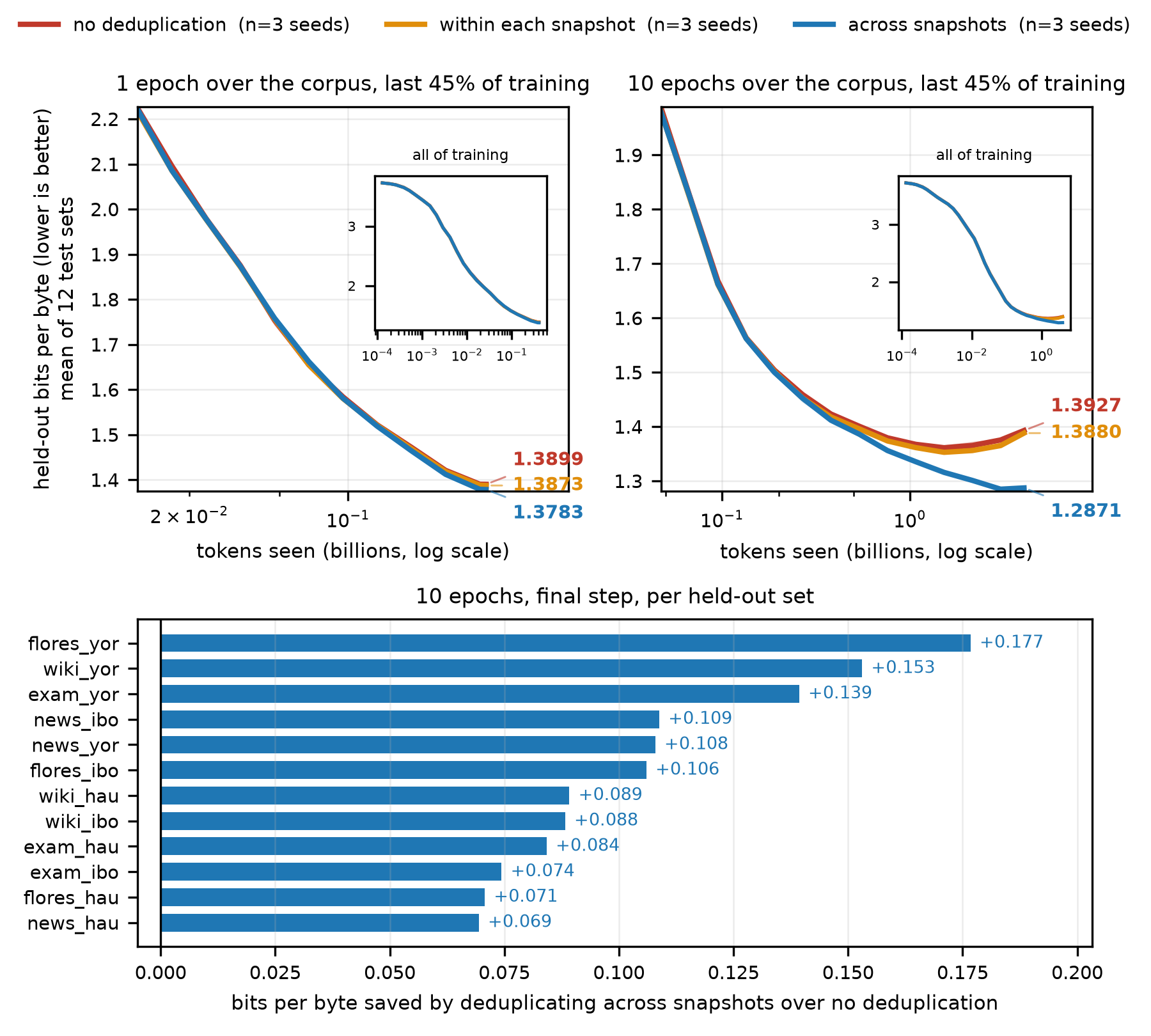}
\caption{Deduplication ablation on an earlier pool of 18 snapshots, \DedupAblTokens{} tokens per version: held-out bits per byte, mean of the 12 sets, for no deduplication, deduplication within each snapshot and deduplication across snapshots, at 1 and 10 epochs (top: the last 45\% of training; inset: the whole run), 3 seeds each; bottom, the gain of deduplication across snapshots over no deduplication per held-out set at 10 epochs.}
\label{fig:dedup}
\end{figure}

First, as a preliminary experiment to decide how to deduplicate, we test whether deduplication across snapshots improves on the general pipeline. FineWeb deduplicates each snapshot independently, after finding that deduplicating across all snapshots did not improve performance \citep{penedo2024fineweb}. To test this, we sample \DedupAblTokens{} tokens from each of three versions of an earlier Common Crawl pool of 18 snapshots: without deduplication, with deduplication within each snapshot, and with deduplication across snapshots. We then train the same model three times on each version and compare the loss at 1 and 10 epochs. Deduplication across snapshots gives the lowest loss at both, and its advantage grows by the tenth epoch: \DedupAblAcrossTen{} against \DedupAblNoneTen{} bits per byte without deduplication and \DedupAblWithinTen{} with deduplication within each snapshot (Figure~\ref{fig:dedup}). Without deduplication across snapshots the model overfits the repeated documents, and its loss rises again before the tenth epoch. We therefore deduplicate across snapshots.

Second, we compare the documents our classifier keeps against a random sample. Both come from the pool at the end of the Common Crawl pipeline, with the re-crawl but before we incorporate FineWeb-2: one version keeps the documents our classifier scores above 0.5, the other is a random sample of the same pool without classifier filtering. After removing the documents that overlap a held-out set, we cut both versions to the same budget of \NineBudget{} tokens. We take whole documents in a seeded random order, with the same number of tokens per language and no site above 20\% of a language's tokens. We then train the model five times on each.

After 1 epoch the classifier's version wins on \NineWinOne{} of the 12 held-out sets and loses on none (a win means that every seed of one version is below every seed of the other; Table~\ref{tab:tallies}), and ties on the rest (mean \NineMeanClsOne{} against \NineMeanRandomOne{} bits per byte). After 10 epochs the two are nearly tied at the final step (\NineMeanClsTen{} against \NineMeanRandomTen{}), with \NineWinTen{} wins, \NineLossTen{} losses and \NineTieTen{} ties within seed variation.

If we instead compare each model at its own best step, to account for overfitting, the classifier's version wins on \NineBestSetsWinTen{} held-out sets, loses on none and ties on \NineBestSetsTieTen{} (Table~\ref{tab:tallies}; per held-out set in Figure~\ref{fig:ninediff}, Appendix~\ref{app:perset}).

\begin{table}[t]
\centering\footnotesize
\resizebox{\linewidth}{!}{\begin{tabular}{llcccccc}
\toprule
 & & \multicolumn{2}{c}{1 epoch, final step} & \multicolumn{2}{c}{10 epochs, final step} & \multicolumn{2}{c}{10 epochs, best step} \\
\cmidrule(lr){3-4}\cmidrule(lr){5-6}\cmidrule(lr){7-8}
 & comparison & W / L / T & means & W / L / T & means & W / L / T & means \\
\midrule
\shortstack[l]{same tokens per language,\\no site above 20\%} & our classifier vs random & 9 / 0 / 3 & 1.436 / 1.459 & 5 / 3 / 4 & 1.362 / 1.367 & 6 / 0 / 6 & 1.341 / 1.352 \\ \midrule
\multirow{5}{*}{\shortstack[l]{matched on total\\tokens only}} & ours vs WURA & 9 / 3 / 0 & 1.398 / 1.395 & 8 / 3 / 1 & 1.302 / 1.310 & 8 / 3 / 1 & 1.294 / 1.302 \\
 & ours vs FineWeb-2 & 12 / 0 / 0 & 1.398 / 1.507 & 12 / 0 / 0 & 1.302 / 1.449 & 12 / 0 / 0 & 1.294 / 1.435 \\
 & ours vs MADLAD-400 noisy & 12 / 0 / 0 & 1.398 / 1.536 & 12 / 0 / 0 & 1.302 / 1.454 & 12 / 0 / 0 & 1.294 / 1.440 \\
 & ours vs HPLT 2.0 & 12 / 0 / 0 & 1.398 / 1.531 & 12 / 0 / 0 & 1.302 / 1.464 & 12 / 0 / 0 & 1.294 / 1.451 \\
 & ours vs MADLAD-400 clean & 10 / 0 / 2 & 1.398 / 1.512 & 12 / 0 / 0 & 1.302 / 1.440 & 11 / 0 / 1 & 1.294 / 1.426 \\
\bottomrule
\end{tabular}
}
\caption{Wins, losses and ties (W / L / T) over the 12 held-out sets, 5 seeds per version: a win means every seed of the first
version has lower loss than every seed of the second, and a tie means the seeds overlap. ``means'': mean bits per byte over the 12 sets, first / second version.
Best step: each version's evaluation step with the lowest mean loss over the 12 sets; it is picked on the same sets it is scored on, so it is optimistic for every version alike. The model is evaluated at the final step and at steps spaced by a factor of $\sqrt{2}$.
Top: our classifier against a random sample (Section~\ref{sec:ablation}). Bottom: corpora matched on total unique tokens only
(Section~\ref{sec:comparison}).}
\label{tab:tallies}
\end{table}

\section{Comparison with other corpora}\label{sec:comparison}

Finally, we run a comparison between our corpus and the other corpora that cover these languages: WURA \citep{oladipo2023wura}, FineWeb-2 \citep{penedo2025fineweb2}, MADLAD-400 noisy and clean \citep{kudugunta2023madlad} and HPLT 2.0 \citep{burchell2025hplt}. We perform the same test as in the ablations and pretrain the same \ModelParamsM{}-parameter model on \TwelveBudget{} unique tokens of each corpus, the size of the smallest one, WURA. Each corpus is deduplicated within itself and decontaminated with our 13-word rule (Section~\ref{sec:ablation}), and the corpora are matched on total tokens only, so each keeps its own language mix and sites (Table~\ref{tab:corpora}). The larger corpora are cut to this size by taking whole documents in a seeded random order; \corpusname{} keeps 55.1\% of its released tokens. We then train the model five times on each, for 1 and 10 epochs.

After 1 epoch, \corpusname{} has lower held-out loss than every other corpus except WURA, which it does not beat (mean \TwelveMeanOursOne{} against \TwelveMeanWuraOne{} bits per byte). By the tenth epoch \corpusname{} is ahead of all of them on the mean over the 12 held-out sets (Tables~\ref{tab:tallies} and~\ref{tab:corpora}; per held-out set in Figure~\ref{fig:corporadiff}, Appendix~\ref{app:perset}). On this mean, \corpusname{} is 0.0079 bits per byte below WURA (5 seeds). It has lower mean loss than WURA on all six exam and FLORES sets (mean gap 0.040 bits per byte) and on two of the three Wikipedia sets. It has higher mean loss on four sets: by 0.002 bits per byte on the Hausa news subset, which is a tie by the rule of Table~\ref{tab:tallies}, and by 0.06 to 0.08 on the Igbo news, Yor\`ub\'a news and Yor\`ub\'a Wikipedia subsets.

Since some corpora reach their lowest loss earlier than ours (step \TwelveFwBestStepOtherTen{} against \TwelveFwBestStepTen{}; training curves in Appendix~\ref{app:curves}), we also compare each model at its own best step, to account for overfitting (Table~\ref{tab:tallies}). The result holds: \corpusname{} wins on all \TwelveFwBestSetsWinTen{} held-out sets against FineWeb-2, MADLAD-400 noisy and HPLT 2.0, on \TwelveMadladCleanBestSetsWinTen{} against MADLAD-400 clean with \TwelveMadladCleanBestSetsTieTen{} tie, and against WURA it wins on \TwelveWuraBestSetsWinTen{}, loses on \TwelveWuraBestSetsLossTen{} and ties on \TwelveWuraBestSetsTieTen.

\begin{table}[t]
\centering\footnotesize
\resizebox{\linewidth}{!}{\begin{tabular}{lrrrrrr}
\toprule
 & \corpusname{} & WURA & FineWeb-2 & MADLAD-400 noisy & HPLT 2.0 & MADLAD-400 clean \\
\midrule
\multicolumn{7}{l}{\emph{Training sets, 290{,}447{,}647 unique tokens each}} \\
Hausa, \% of tokens & 75.0 & 66.6 & 64.9 & 44.1 & 59.5 & 50.6 \\
Igbo, \% of tokens & 15.0 & 16.5 & 19.3 & 37.9 & 18.8 & 24.7 \\
Yor\`ub\'a, \% of tokens & 10.0 & 16.9 & 15.8 & 17.9 & 21.7 & 24.7 \\
bytes of text, millions & 1{,}195 & 1{,}170 & 1{,}216 & 998 & 1{,}154 & 1{,}189 \\
bytes per token & 4.12 & 4.04 & 4.19 & 3.44 & 3.98 & 4.10 \\
sites & 3{,}464 & 2{,}058 & 14{,}182 & -- & 11{,}686 & -- \\
\midrule
\multicolumn{7}{l}{\emph{Bits per byte, 10 epochs, mean $\pm$ sd over 5 seeds}} \\
\quad all 12 sets & \textbf{1.302\,{\scriptsize$\pm$0.001}} & 1.310\,{\scriptsize$\pm$0.002} & 1.449\,{\scriptsize$\pm$0.002} & 1.454\,{\scriptsize$\pm$0.001} & 1.464\,{\scriptsize$\pm$0.003} & 1.440\,{\scriptsize$\pm$0.002} \\
\quad without Wikipedia (9) & \textbf{1.328\,{\scriptsize$\pm$0.002}} & 1.340\,{\scriptsize$\pm$0.002} & 1.421\,{\scriptsize$\pm$0.001} & 1.432\,{\scriptsize$\pm$0.001} & 1.445\,{\scriptsize$\pm$0.003} & 1.398\,{\scriptsize$\pm$0.002} \\
\quad Hausa (4) & \textbf{1.234\,{\scriptsize$\pm$0.001}} & 1.251\,{\scriptsize$\pm$0.001} & 1.323\,{\scriptsize$\pm$0.001} & 1.347\,{\scriptsize$\pm$0.002} & 1.314\,{\scriptsize$\pm$0.001} & 1.315\,{\scriptsize$\pm$0.002} \\
\quad Igbo (4) & \textbf{1.305\,{\scriptsize$\pm$0.002}} & 1.314\,{\scriptsize$\pm$0.002} & 1.402\,{\scriptsize$\pm$0.002} & 1.442\,{\scriptsize$\pm$0.002} & 1.419\,{\scriptsize$\pm$0.002} & 1.413\,{\scriptsize$\pm$0.001} \\
\quad Yor\`ub\'a (4) & 1.366\,{\scriptsize$\pm$0.003} & \textbf{1.364\,{\scriptsize$\pm$0.004}} & 1.622\,{\scriptsize$\pm$0.004} & 1.573\,{\scriptsize$\pm$0.003} & 1.659\,{\scriptsize$\pm$0.008} & 1.593\,{\scriptsize$\pm$0.005} \\
\quad Hausa without Wikipedia (3) & \textbf{1.256\,{\scriptsize$\pm$0.001}} & 1.271\,{\scriptsize$\pm$0.001} & 1.298\,{\scriptsize$\pm$0.002} & 1.329\,{\scriptsize$\pm$0.001} & 1.301\,{\scriptsize$\pm$0.002} & 1.287\,{\scriptsize$\pm$0.002} \\
\quad Igbo without Wikipedia (3) & 1.356\,{\scriptsize$\pm$0.002} & \textbf{1.354\,{\scriptsize$\pm$0.002}} & 1.391\,{\scriptsize$\pm$0.002} & 1.448\,{\scriptsize$\pm$0.001} & 1.424\,{\scriptsize$\pm$0.002} & 1.405\,{\scriptsize$\pm$0.001} \\
\quad Yor\`ub\'a without Wikipedia (3) & \textbf{1.373\,{\scriptsize$\pm$0.004}} & 1.397\,{\scriptsize$\pm$0.004} & 1.574\,{\scriptsize$\pm$0.004} & 1.519\,{\scriptsize$\pm$0.002} & 1.609\,{\scriptsize$\pm$0.006} & 1.502\,{\scriptsize$\pm$0.004} \\
\midrule
\multicolumn{7}{l}{\emph{Bits per byte, 1 epoch, mean $\pm$ sd over 5 seeds}} \\
\quad all 12 sets & 1.398\,{\scriptsize$\pm$0.002} & \textbf{1.395\,{\scriptsize$\pm$0.001}} & 1.507\,{\scriptsize$\pm$0.001} & 1.536\,{\scriptsize$\pm$0.003} & 1.531\,{\scriptsize$\pm$0.001} & 1.512\,{\scriptsize$\pm$0.002} \\
\quad without Wikipedia (9) & \textbf{1.403\,{\scriptsize$\pm$0.002}} & 1.412\,{\scriptsize$\pm$0.001} & 1.475\,{\scriptsize$\pm$0.001} & 1.508\,{\scriptsize$\pm$0.003} & 1.507\,{\scriptsize$\pm$0.001} & 1.469\,{\scriptsize$\pm$0.003} \\
\quad Hausa (4) & \textbf{1.308\,{\scriptsize$\pm$0.002}} & 1.321\,{\scriptsize$\pm$0.000} & 1.375\,{\scriptsize$\pm$0.002} & 1.427\,{\scriptsize$\pm$0.002} & 1.376\,{\scriptsize$\pm$0.002} & 1.381\,{\scriptsize$\pm$0.002} \\
\quad Igbo (4) & \textbf{1.394\,{\scriptsize$\pm$0.001}} & 1.397\,{\scriptsize$\pm$0.001} & 1.463\,{\scriptsize$\pm$0.002} & 1.510\,{\scriptsize$\pm$0.003} & 1.486\,{\scriptsize$\pm$0.002} & 1.476\,{\scriptsize$\pm$0.002} \\
\quad Yor\`ub\'a (4) & 1.492\,{\scriptsize$\pm$0.005} & \textbf{1.468\,{\scriptsize$\pm$0.003}} & 1.684\,{\scriptsize$\pm$0.002} & 1.672\,{\scriptsize$\pm$0.005} & 1.731\,{\scriptsize$\pm$0.001} & 1.678\,{\scriptsize$\pm$0.005} \\
\quad Hausa without Wikipedia (3) & \textbf{1.313\,{\scriptsize$\pm$0.002}} & 1.327\,{\scriptsize$\pm$0.001} & 1.348\,{\scriptsize$\pm$0.002} & 1.403\,{\scriptsize$\pm$0.003} & 1.355\,{\scriptsize$\pm$0.002} & 1.351\,{\scriptsize$\pm$0.001} \\
\quad Igbo without Wikipedia (3) & 1.429\,{\scriptsize$\pm$0.000} & \textbf{1.424\,{\scriptsize$\pm$0.001}} & 1.451\,{\scriptsize$\pm$0.001} & 1.510\,{\scriptsize$\pm$0.003} & 1.484\,{\scriptsize$\pm$0.002} & 1.465\,{\scriptsize$\pm$0.003} \\
\quad Yor\`ub\'a without Wikipedia (3) & \textbf{1.468\,{\scriptsize$\pm$0.004}} & 1.484\,{\scriptsize$\pm$0.002} & 1.626\,{\scriptsize$\pm$0.002} & 1.610\,{\scriptsize$\pm$0.005} & 1.683\,{\scriptsize$\pm$0.002} & 1.591\,{\scriptsize$\pm$0.004} \\
\bottomrule
\end{tabular}
}
\caption{The six training sets and their results. Top: language shares, bytes of text and bytes per token of the
training set (measured on the training file) and sites (MADLAD-400 publishes no URLs); Bible and Wikipedia shares are in Table~\ref{tab:profile}. Bottom: bits per byte, mean $\pm$ standard deviation (sd) over 5 seeds of the mean over each group of held-out sets; lowest mean
in bold. Per held-out set: Tables~\ref{tab:setsten} and~\ref{tab:setsone}.}
\label{tab:corpora}
\end{table}

\section{Limitations and future work}
We evaluate with one model size, \ModelParamsM{} parameters, and with one measure, bits per byte on held-out text. We did not compute a confidence interval over held-out documents, and we do not test downstream tasks. The same tokenizer, trained on part of our own early Common Crawl pool, is used for every corpus. The held-out sets were selected by us, and the news sets may share sources with some of the corpora. We also did not test on informal or code-switched text.

The comparison with other corpora matches total tokens only, so the corpora differ in how much text a token covers (\TwelveBytesPerTokenRange{} bytes per token; the same budget is \TwelveMadladBytesDeficit{} less text for MADLAD-400 noisy than for ours), in their language mix (\TwelveShareMadladIbo{} of MADLAD-400 noisy is Igbo, against 24.7\% of MADLAD-400 clean) and in their share of Wikipedia (ig.wikipedia.org is \TwelveIboTopShareOurs{} of the Igbo in our training set). \TwelveOverlapTotal{} of the tokens in our training set is also in the FineWeb-2 training set of the comparison (the same document or a near duplicate), and the released corpus takes \RecipeFoldSharePct{} of its tokens from FineWeb-2. MADLAD-400 publishes no URLs, so for it we cannot remove held-out Wikipedia articles by title.

Our test set for the classifier is small, 60 documents per language, and nearly all of its Yor\`ub\'a documents are labelled keep. Against a random sample, the classifier's advantage after one epoch becomes a near tie after ten. Additionally, the deduplication ablation was run on an earlier, smaller pool.

Machine-translated text is filtered by URL rules only, so some of it may pass both our filters and the classifier. We did not ablate these rules or the other rule filters. We apply no Unicode normalisation to the text, and the share of Yor\`ub\'a words that carry tone marks varies widely across the training sets and the held-out sets (Appendix~\ref{app:unicode}). We also have no topic labels for the documents.

We do not remove personal data from the text; the dataset card describes how to request the removal of a document.

In future work, we plan to scale up data collection: recruiting more annotators to label more documents, extending the pipeline to other low-resource Nigerian languages, and training better classifiers on the larger set of labels.

\section{Conclusion}
We introduced \corpusname{}, a corpus of \RecipeTokensM{} tokens of Hausa, Igbo and Yor\`ub\'a web text built from 30 Common Crawl snapshots, a re-crawl of news and community sites and the FineWeb-2 documents we did not already have, all filtered with a quality classifier trained on human labels. The classifier's selection has lower held-out loss than a random sample of the same size after one epoch and is nearly tied with it after ten. When a model is pretrained on the same token budget for ten epochs, \corpusname{} gives lower mean held-out loss than WURA, FineWeb-2, MADLAD-400 and HPLT 2.0. By token count, it is also the largest in total of the filtered corpora we compare. Finally, we release the corpus, the classifier and the code: code at \codeurl; the corpus (\RecipeDocs{} documents, \RecipeTokens{} tokens) at \dataurl. The corpus is released under the \datalicence{}, the licence that FineWeb and FineWeb-2 use.

\FloatBarrier
\ifanon\else\acks{Ruggero Marino Lazzaroni and Jana Lasser have received funding from the European Research Council (ERC) under the European Union's Horizon Europe programme (Grant agreement No.~101160928). The authors declare no competing interests.\par\medskip\noindent Claude (Anthropic) was used to refine the draft of the text, the appendices and the captions. The authors checked all text and are responsible for it.}\fi

\bibliography{refs}

\appendix
\counterwithin{table}{section}\counterwithin{figure}{section}   
\clearpage
\section{Corpus statistics}\label{app:corpus}
\begin{table}[!htbp]
\centering\footnotesize
\resizebox{\linewidth}{!}{\begin{tabular}{lrrrr}
\toprule
 & Hausa & Igbo & Yor\`ub\'a & total \\
\midrule
\multicolumn{5}{l}{\emph{Common Crawl, 30 snapshots (documents)}} \\
pages identified as the language (GlotLID) & 2{,}389{,}544 & 682{,}372 & 1{,}027{,}604 & 4{,}099{,}520 \\
\quad tokens & 4{,}178{,}020{,}377 & 1{,}259{,}393{,}944 & 2{,}021{,}624{,}732 & 7{,}459{,}039{,}053 \\
\quad $-$ wiki infrastructure pages & 70{,}997 & 39{,}983 & 116{,}299 & 227{,}279 \\
\quad $-$ MT: localisation sites & 248{,}494 & 164{,}394 & 230{,}871 & 643{,}759 \\
\quad $-$ MT: translated-path URLs & 223{,}681 & 157{,}277 & 185{,}666 & 566{,}624 \\
\quad $-$ Gopher quality & 480{,}725 & 81{,}271 & 236{,}487 & 798{,}483 \\
\quad $-$ Gopher repetition & 284{,}563 & 35{,}057 & 63{,}057 & 382{,}677 \\
\quad $-$ too few stopwords & 14{,}968 & 0 & 11{,}969 & 26{,}937 \\
kept by the filters & 1{,}066{,}116 & 204{,}390 & 183{,}255 & 1{,}453{,}761 \\
\quad tokens & 961{,}460{,}115 & 209{,}320{,}107 & 183{,}310{,}897 & 1{,}354{,}091{,}119 \\
\quad $-$ duplicates within a snapshot & 24{,}233 & 4{,}987 & 8{,}599 & 37{,}819 \\
\quad $-$ duplicates across snapshots & 535{,}025 & 108{,}856 & 111{,}077 & 754{,}958 \\
unique & 506{,}858 & 90{,}547 & 63{,}579 & 660{,}984 \\
\quad tokens & 370{,}426{,}670 & 86{,}486{,}921 & 68{,}127{,}638 & 525{,}041{,}229 \\
\quad $-$ held-out overlap or held-out Wikipedia page & 2{,}045 & 1{,}441 & 287 & 3{,}773 \\
\quad $-$ our classifier $p \le 0.5$ & 132{,}841 & 26{,}609 & 20{,}710 & 180{,}160 \\
kept & 371{,}972 & 62{,}497 & 42{,}582 & 477{,}051 \\
\quad tokens & 252{,}281{,}663 & 65{,}677{,}392 & 39{,}091{,}620 & 357{,}050{,}675 \\
\midrule
\multicolumn{5}{l}{\emph{Re-crawl (documents; the first steps are counted over all languages)}} \\
re-crawled pages & & & & 119{,}317 \\
not already in Common Crawl (same URL or near duplicate) & & & & 69{,}050 \\
after removing exact repeats within a site & & & & 67{,}967 \\
after removing garbled and banner-only pages & & & & 67{,}901 \\
after MinHash near-duplicate removal within the re-crawl & & & & 64{,}507 \\
after removing listing pages (index and tag URLs) & & & & 58{,}628 \\
in hau/ibo/yor & 54{,}176 & 1{,}443 & 3{,}009 & 58{,}628 \\
\quad $-$ held-out overlap or held-out Wikipedia page & 55 & 0 & 0 & 55 \\
kept by our classifier $p>0.5$ & 50{,}252 & 1{,}341 & 2{,}876 & 54{,}469 \\
\quad tokens & 19{,}251{,}331 & 1{,}446{,}417 & 798{,}022 & 21{,}495{,}770 \\
\midrule
\multicolumn{5}{l}{\emph{Incorporated FineWeb-2 documents}} \\
FineWeb-2 train, as published & 570{,}004 & 98{,}785 & 79{,}999 & 748{,}788 \\
after boilerplate, rule filters and our language ID & & & & 490{,}227 \\
after MinHash near-duplicate removal within FineWeb-2 & & & & 478{,}064 \\
not in our pool & 304{,}580 & 13{,}521 & 18{,}197 & 336{,}298 \\
\quad $-$ near duplicate of a pool document & 4{,}483 & 109 & 561 & 5{,}153 \\
\quad $-$ held-out overlap or held-out Wikipedia page & 471 & 173 & 149 & 793 \\
\quad $-$ our classifier $p \le 0.5$ & 5{,}211 & 235 & 109 & 5{,}555 \\
kept & 294{,}415 & 13{,}004 & 17{,}378 & 324{,}797 \\
\quad tokens & 123{,}854{,}605 & 12{,}283{,}124 & 12{,}723{,}503 & 148{,}861{,}232 \\
\midrule
\emph{Released corpus}: documents & 716{,}639 & 76{,}842 & 62{,}836 & 856{,}317 \\
\emph{Released corpus}: tokens & 395{,}387{,}599 & 79{,}406{,}933 & 52{,}613{,}145 & 527{,}407{,}677 \\
\bottomrule
\end{tabular}
}
\caption{The pipeline per language and source, in documents (tokens where counted); the totals are those of Figure~\ref{fig:pipeline}. MT: machine translation; hau, ibo, yor: Hausa, Igbo, Yor\`ub\'a.
\src{\texttt{results/filtered\_CC-MAIN-*.json} and the logs \texttt{dedup\_all30}, \texttt{release\_sizes}, \texttt{recrawl\_build\_partial\_0928} and \texttt{fineweb2\_pool} in \texttt{results/official/builds/}}}
\label{tab:funnel}
\end{table}

\begin{table}[!htbp]
\centering\small
\resizebox{\linewidth}{!}{\begin{tabular}{lrrrr}
\toprule
 & Hausa & Igbo & Yor\`ub\'a & total \\
\midrule
\multicolumn{5}{l}{\emph{Common Crawl, 30 snapshots, and the re-crawl}} \\
documents, incl.\ duplicates across snapshots & 1{,}096{,}059 & 200{,}846 & 177{,}665 & 1{,}474{,}570 \\
tokens, incl.\ duplicates & 945{,}380{,}526 & 207{,}092{,}409 & 174{,}787{,}215 & 1{,}327{,}260{,}150 \\
documents, unique & 561{,}034 & 91{,}990 & 66{,}588 & 719{,}612 \\
tokens, unique, decontaminated & 389{,}557{,}510 & 86{,}728{,}541 & 68{,}783{,}301 & 545{,}069{,}352 \\
\quad of which re-crawl, \% of tokens & 5.3 & 1.7 & 1.2 & 4.2 \\
our classifier $p \le 0.5$ would remove, \% of tokens & 30.3 & 22.6 & 42.0 &  \\
\midrule
\multicolumn{5}{l}{\emph{Incorporated FineWeb-2 documents: not in our pool, after our filters}} \\
documents & 304{,}580 & 13{,}521 & 18{,}197 & 336{,}298 \\
tokens & 136{,}459{,}882 & 12{,}622{,}384 & 13{,}228{,}164 & 162{,}310{,}430 \\
\midrule
\multicolumn{5}{l}{\emph{Released corpus: our classifier $p>0.5$, no site cap, no language quota}} \\
documents & 716{,}639 & 76{,}842 & 62{,}836 & 856{,}317 \\
tokens & 395{,}387{,}599 & 79{,}406{,}933 & 52{,}613{,}145 & 527{,}407{,}677 \\
sites & 2{,}580 & 973 & 1{,}563 &  \\
\bottomrule
\end{tabular}
}
\caption{Our corpus per language, tokens in our tokenizer. Top: the Common Crawl and re-crawl pool. Middle: the incorporated FineWeb-2 documents. Bottom: the corpus as released (our classifier, $p>0.5$), with no site cap and no language quota.
\src{\texttt{results/official/data.md}, \texttt{results/official/builds/\{fineweb2\_pool,release\_sizes\}.log}}}
\label{tab:corpus}
\end{table}

\begin{table}[!htbp]
\centering\small
\resizebox{\linewidth}{!}{\begin{tabular}{lrrrrl}
\toprule
 & \multicolumn{3}{c}{\% of tokens from} & top-10 sites & \\
language & Common Crawl & re-crawl & FineWeb-2 & \% of tokens & biggest sites (\%) \\
\midrule
Hausa & 63.8 & 4.9 & 31.3 & 54.5 & \scriptsize ha.wikipedia.org 13.6, hausa.legit.ng 13.2, hausa.leadership.ng 9.9 \\
Igbo & 82.7 & 1.8 & 15.5 & 80.5 & \scriptsize ig.wikipedia.org 53.3, lawandmore.com.ng 6.4, jw.org 6.0 \\
Yor\`ub\'a & 74.3 & 1.5 & 24.2 & 51.0 & \scriptsize yo.wikipedia.org 16.9, alaroye.org 8.0, jw.org 8.0 \\
\bottomrule
\end{tabular}
}
\caption{The released corpus per language: share of tokens by source, and site concentration.
\src{\texttt{results/official/builds/release\_sizes.log}}}
\label{tab:sources}
\end{table}

\begin{table}[!htbp]
\centering\footnotesize
\begin{tabular}{lrrrrrrrr}
\toprule
 & \multicolumn{4}{c}{Bible sites, \% of tokens} & \multicolumn{4}{c}{Wikipedia, \% of tokens} \\
corpus & Hausa & Igbo & Yor\`ub\'a & all & Hausa & Igbo & Yor\`ub\'a & all \\
\midrule
\corpusname{}, released & 0.8 & 7.1 & 10.2 & 2.7 & 13.9 & 53.7 & 19.0 & 20.4 \\
\midrule
WURA & 2.3 & 19.9 & 22.3 & 8.6 & 5.4 & 14.2 & 6.8 & 7.1 \\
FineWeb-2 & 0.7 & 4.2 & 8.1 & 2.6 & 0.4 & 0.5 & 0.4 & 0.4 \\
HPLT 2.0 & 0.7 & 14.1 & 5.7 & 4.3 & 1.4 & 0.8 & 0.9 & 1.2 \\
\bottomrule
\end{tabular}

\caption{Share of tokens from Bible sites (jw.org, hosts containing ``bible'', ``biblica'' or ``beblia'') and from
Wikipedia (*.wikipedia.org), for the released corpus and for the training sets of the other corpora in Section~\ref{sec:comparison}. Web corpora for low-resource languages are often made up largely of Bible and Wikipedia text; we measure these shares by domain, following FineWeb-2 \citep{penedo2025fineweb2}. MADLAD-400 publishes no URLs and is not included. \src{\texttt{results/official/corpus\_profile.md}, \texttt{release\_sizes.log}}}
\label{tab:profile}
\end{table}

\clearpage
\section{Per-set results}\label{app:perset}
\begin{table}[!htbp]
\centering\footnotesize
\resizebox{\linewidth}{!}{\begin{tabular}{lrrrrrr}
\toprule
held-out set & \corpusname{} & WURA & FineWeb-2 & MADLAD-400 noisy & HPLT 2.0 & MADLAD-400 clean \\
\midrule
exam\_hau & \textbf{1.510\,{\scriptsize$\pm$0.004}} & 1.531\,{\scriptsize$\pm$0.004} & 1.573\,{\scriptsize$\pm$0.006} & 1.555\,{\scriptsize$\pm$0.003} & 1.539\,{\scriptsize$\pm$0.004} & 1.529\,{\scriptsize$\pm$0.003} \\
exam\_ibo & \textbf{1.373\,{\scriptsize$\pm$0.005}} & 1.419\,{\scriptsize$\pm$0.004} & 1.422\,{\scriptsize$\pm$0.002} & 1.421\,{\scriptsize$\pm$0.003} & 1.419\,{\scriptsize$\pm$0.004} & 1.390\,{\scriptsize$\pm$0.003} \\
exam\_yor & \textbf{1.349\,{\scriptsize$\pm$0.010}} & 1.447\,{\scriptsize$\pm$0.008} & 1.591\,{\scriptsize$\pm$0.007} & 1.485\,{\scriptsize$\pm$0.007} & 1.599\,{\scriptsize$\pm$0.014} & 1.500\,{\scriptsize$\pm$0.011} \\
flores\_hau & \textbf{1.313\,{\scriptsize$\pm$0.001}} & 1.340\,{\scriptsize$\pm$0.001} & 1.333\,{\scriptsize$\pm$0.001} & 1.377\,{\scriptsize$\pm$0.002} & 1.353\,{\scriptsize$\pm$0.001} & 1.332\,{\scriptsize$\pm$0.002} \\
flores\_ibo & \textbf{1.548\,{\scriptsize$\pm$0.001}} & 1.557\,{\scriptsize$\pm$0.002} & 1.566\,{\scriptsize$\pm$0.002} & 1.605\,{\scriptsize$\pm$0.002} & 1.596\,{\scriptsize$\pm$0.002} & 1.561\,{\scriptsize$\pm$0.002} \\
flores\_yor & \textbf{1.619\,{\scriptsize$\pm$0.003}} & 1.660\,{\scriptsize$\pm$0.003} & 1.895\,{\scriptsize$\pm$0.009} & 1.755\,{\scriptsize$\pm$0.004} & 1.941\,{\scriptsize$\pm$0.008} & 1.746\,{\scriptsize$\pm$0.003} \\
news\_hau & 0.943\,{\scriptsize$\pm$0.001} & \textbf{0.942\,{\scriptsize$\pm$0.001}} & 0.989\,{\scriptsize$\pm$0.001} & 1.054\,{\scriptsize$\pm$0.001} & 1.010\,{\scriptsize$\pm$0.002} & 1.002\,{\scriptsize$\pm$0.001} \\
news\_ibo & 1.147\,{\scriptsize$\pm$0.001} & \textbf{1.086\,{\scriptsize$\pm$0.002}} & 1.186\,{\scriptsize$\pm$0.003} & 1.318\,{\scriptsize$\pm$0.002} & 1.257\,{\scriptsize$\pm$0.001} & 1.263\,{\scriptsize$\pm$0.001} \\
news\_yor & 1.151\,{\scriptsize$\pm$0.002} & \textbf{1.083\,{\scriptsize$\pm$0.002}} & 1.237\,{\scriptsize$\pm$0.002} & 1.318\,{\scriptsize$\pm$0.002} & 1.286\,{\scriptsize$\pm$0.002} & 1.259\,{\scriptsize$\pm$0.002} \\
wiki\_hau & \textbf{1.169\,{\scriptsize$\pm$0.003}} & 1.192\,{\scriptsize$\pm$0.003} & 1.398\,{\scriptsize$\pm$0.005} & 1.402\,{\scriptsize$\pm$0.005} & 1.355\,{\scriptsize$\pm$0.003} & 1.397\,{\scriptsize$\pm$0.004} \\
wiki\_ibo & \textbf{1.153\,{\scriptsize$\pm$0.002}} & 1.193\,{\scriptsize$\pm$0.003} & 1.435\,{\scriptsize$\pm$0.005} & 1.424\,{\scriptsize$\pm$0.004} & 1.404\,{\scriptsize$\pm$0.002} & 1.436\,{\scriptsize$\pm$0.002} \\
wiki\_yor & 1.347\,{\scriptsize$\pm$0.008} & \textbf{1.268\,{\scriptsize$\pm$0.007}} & 1.766\,{\scriptsize$\pm$0.011} & 1.734\,{\scriptsize$\pm$0.014} & 1.811\,{\scriptsize$\pm$0.025} & 1.868\,{\scriptsize$\pm$0.016} \\
\bottomrule
\end{tabular}
}
\caption{Bits per byte per held-out set (sets as in Table~\ref{tab:heldout}) after 10 epochs, mean $\pm$ sd over 5 seeds; lowest mean in bold.}
\label{tab:setsten}
\end{table}
\begin{table}[!htbp]
\centering\footnotesize
\resizebox{\linewidth}{!}{\begin{tabular}{lrrrrrr}
\toprule
held-out set & \corpusname{} & WURA & FineWeb-2 & MADLAD-400 noisy & HPLT 2.0 & MADLAD-400 clean \\
\midrule
exam\_hau & \textbf{1.535\,{\scriptsize$\pm$0.005}} & 1.544\,{\scriptsize$\pm$0.003} & 1.592\,{\scriptsize$\pm$0.004} & 1.582\,{\scriptsize$\pm$0.005} & 1.557\,{\scriptsize$\pm$0.004} & 1.555\,{\scriptsize$\pm$0.003} \\
exam\_ibo & \textbf{1.410\,{\scriptsize$\pm$0.002}} & 1.440\,{\scriptsize$\pm$0.002} & 1.445\,{\scriptsize$\pm$0.003} & 1.441\,{\scriptsize$\pm$0.006} & 1.443\,{\scriptsize$\pm$0.005} & 1.414\,{\scriptsize$\pm$0.004} \\
exam\_yor & \textbf{1.415\,{\scriptsize$\pm$0.009}} & 1.491\,{\scriptsize$\pm$0.006} & 1.588\,{\scriptsize$\pm$0.003} & 1.537\,{\scriptsize$\pm$0.010} & 1.658\,{\scriptsize$\pm$0.007} & 1.564\,{\scriptsize$\pm$0.008} \\
flores\_hau & \textbf{1.365\,{\scriptsize$\pm$0.001}} & 1.391\,{\scriptsize$\pm$0.001} & 1.378\,{\scriptsize$\pm$0.002} & 1.443\,{\scriptsize$\pm$0.002} & 1.403\,{\scriptsize$\pm$0.001} & 1.385\,{\scriptsize$\pm$0.002} \\
flores\_ibo & \textbf{1.589\,{\scriptsize$\pm$0.000}} & 1.597\,{\scriptsize$\pm$0.001} & 1.594\,{\scriptsize$\pm$0.002} & 1.635\,{\scriptsize$\pm$0.003} & 1.621\,{\scriptsize$\pm$0.001} & 1.590\,{\scriptsize$\pm$0.002} \\
flores\_yor & \textbf{1.676\,{\scriptsize$\pm$0.002}} & 1.716\,{\scriptsize$\pm$0.001} & 1.902\,{\scriptsize$\pm$0.003} & 1.813\,{\scriptsize$\pm$0.005} & 1.957\,{\scriptsize$\pm$0.004} & 1.799\,{\scriptsize$\pm$0.004} \\
news\_hau & \textbf{1.039\,{\scriptsize$\pm$0.001}} & 1.046\,{\scriptsize$\pm$0.001} & 1.075\,{\scriptsize$\pm$0.002} & 1.184\,{\scriptsize$\pm$0.002} & 1.105\,{\scriptsize$\pm$0.001} & 1.112\,{\scriptsize$\pm$0.001} \\
news\_ibo & 1.288\,{\scriptsize$\pm$0.001} & \textbf{1.236\,{\scriptsize$\pm$0.001}} & 1.315\,{\scriptsize$\pm$0.002} & 1.454\,{\scriptsize$\pm$0.002} & 1.389\,{\scriptsize$\pm$0.002} & 1.392\,{\scriptsize$\pm$0.002} \\
news\_yor & 1.313\,{\scriptsize$\pm$0.002} & \textbf{1.246\,{\scriptsize$\pm$0.002}} & 1.388\,{\scriptsize$\pm$0.003} & 1.480\,{\scriptsize$\pm$0.003} & 1.434\,{\scriptsize$\pm$0.002} & 1.410\,{\scriptsize$\pm$0.002} \\
wiki\_hau & \textbf{1.293\,{\scriptsize$\pm$0.004}} & 1.304\,{\scriptsize$\pm$0.002} & 1.457\,{\scriptsize$\pm$0.006} & 1.500\,{\scriptsize$\pm$0.003} & 1.437\,{\scriptsize$\pm$0.004} & 1.474\,{\scriptsize$\pm$0.002} \\
wiki\_ibo & \textbf{1.290\,{\scriptsize$\pm$0.003}} & 1.313\,{\scriptsize$\pm$0.002} & 1.496\,{\scriptsize$\pm$0.005} & 1.510\,{\scriptsize$\pm$0.004} & 1.490\,{\scriptsize$\pm$0.007} & 1.508\,{\scriptsize$\pm$0.001} \\
wiki\_yor & 1.564\,{\scriptsize$\pm$0.012} & \textbf{1.419\,{\scriptsize$\pm$0.006}} & 1.859\,{\scriptsize$\pm$0.008} & 1.859\,{\scriptsize$\pm$0.005} & 1.874\,{\scriptsize$\pm$0.008} & 1.939\,{\scriptsize$\pm$0.010} \\
\bottomrule
\end{tabular}
}
\caption{Bits per byte per held-out set (sets as in Table~\ref{tab:heldout}) after 1 epoch, mean $\pm$ sd over 5 seeds; lowest mean in bold.}
\label{tab:setsone}
\end{table}

\begin{figure}[!htbp]
\centering
\includegraphics[width=\linewidth]{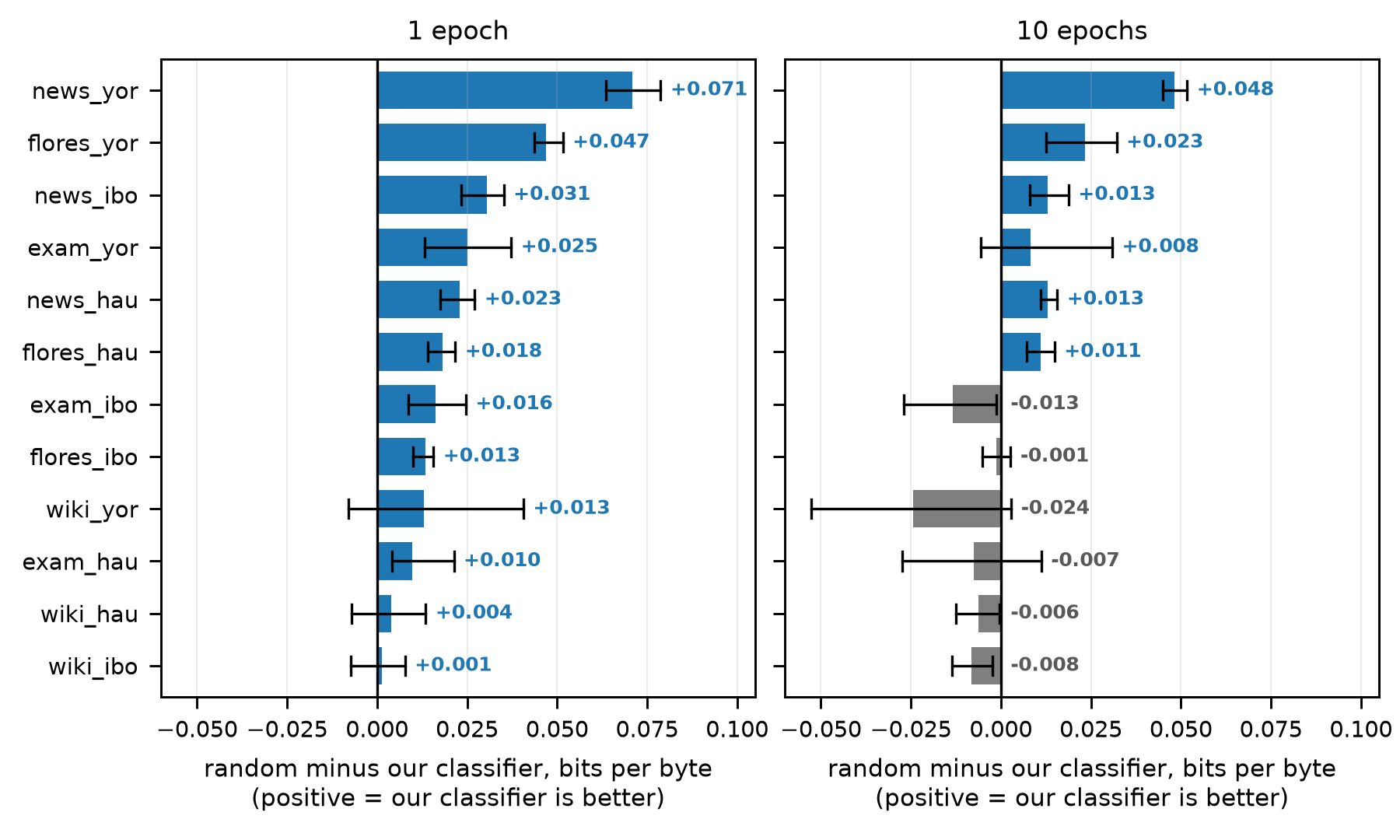}
\caption{Our classifier against a random sample, per held-out set: random minus our classifier's version at the final step (positive = ours better; blue bars ours better, grey bars random better), 1 epoch (left) and 10 epochs (right); bar = difference of the means, whisker = range over all seed pairs, 5 seeds each. Sets sorted by the 1-epoch gap.}
\label{fig:ninediff}
\end{figure}

\begin{figure}[!htbp]
\centering
\includegraphics[width=\linewidth]{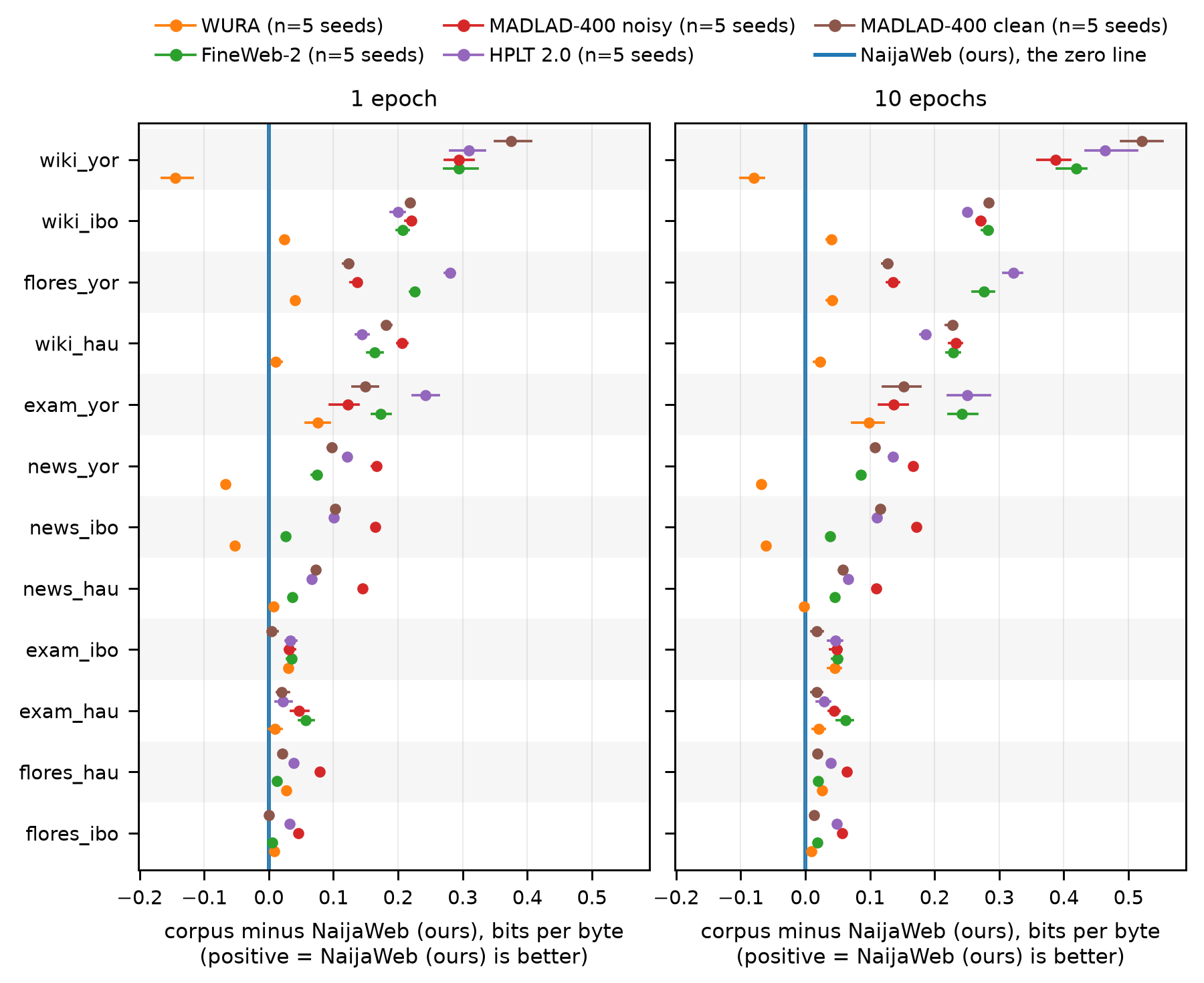}
\caption{Per held-out set: each corpus minus ours (the blue line at zero) at the final step, 1 epoch (left) and 10 epochs (right); positive = ours better; dot = difference of the means, whisker = range over all seed pairs, 5 seeds each. Sets sorted by the mean gap at 10 epochs.}
\label{fig:corporadiff}
\end{figure}

\clearpage
\section{Training curves}\label{app:curves}
\begin{figure}[!htbp]
\centering
\includegraphics[width=\linewidth]{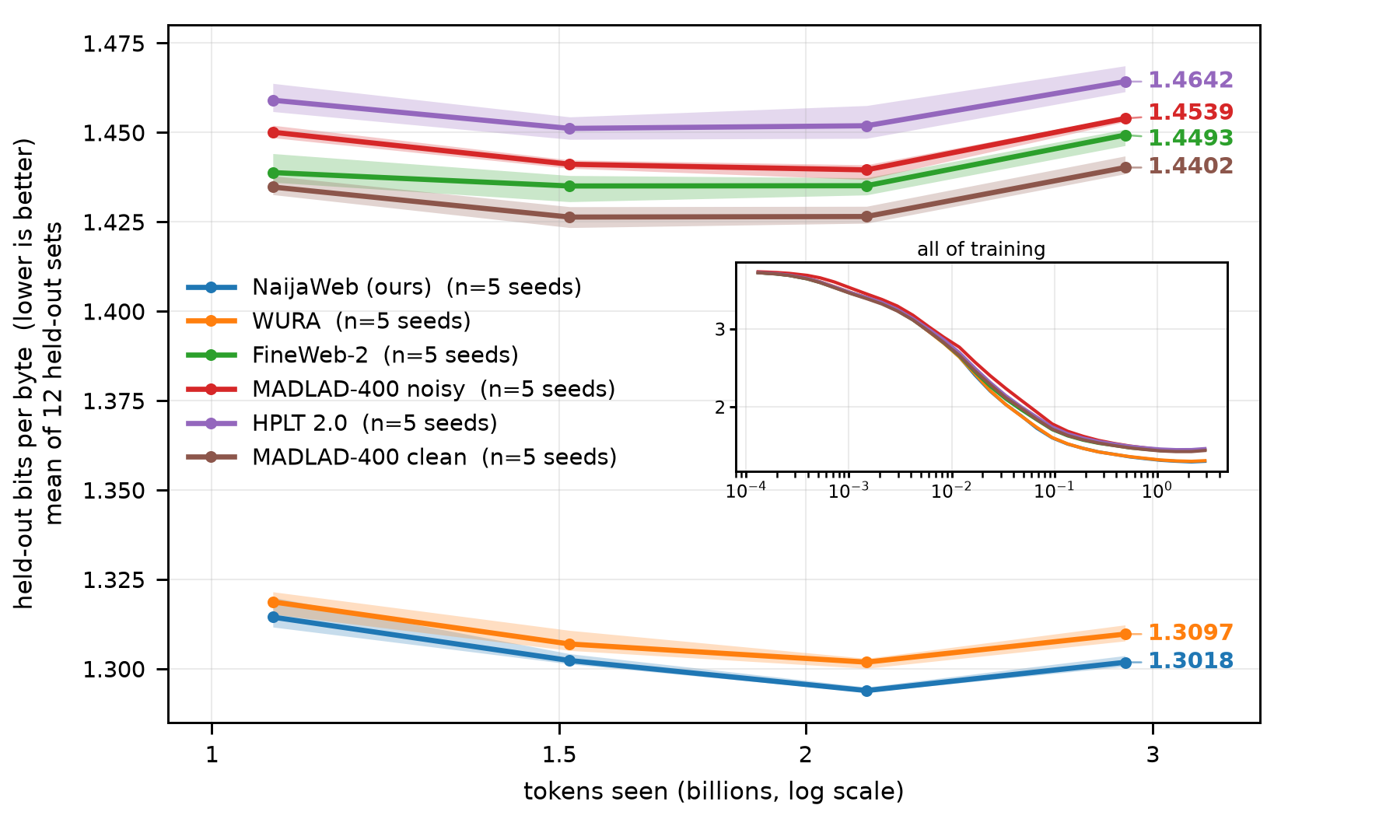}
\caption{Six corpora, 10 epochs: mean bits per byte over the 12 held-out sets, last 70\% of tokens (dots are the \TwelveTenEvalsShown{} evaluation points in this range; log axis), band = seed min--max, 5 seeds; inset: the whole run. The number at each line end is the final value.}
\label{fig:corporacurves}
\end{figure}

\begin{figure}[!htbp]
\centering
\includegraphics[width=\linewidth]{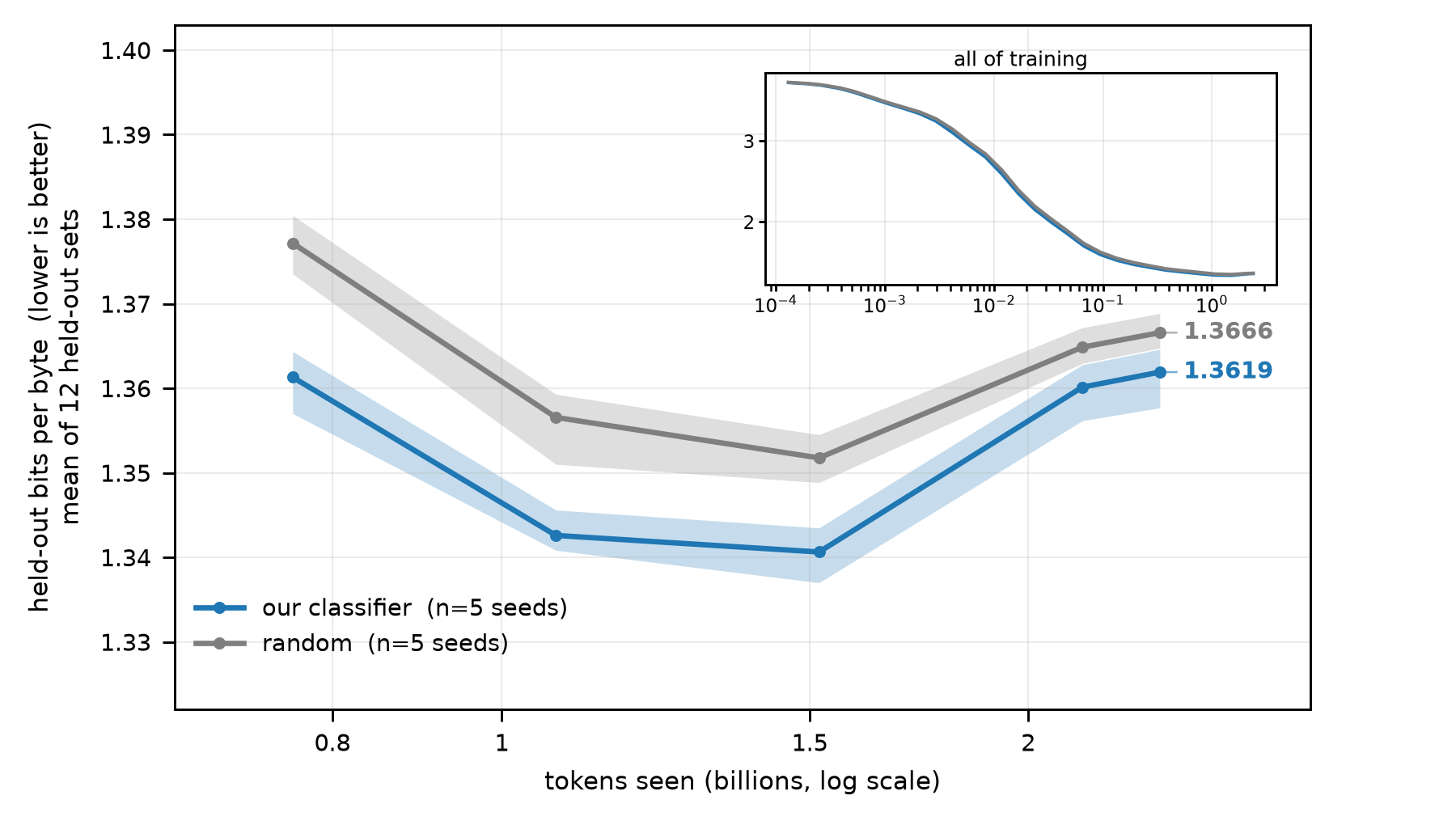}
\caption{Our classifier against a random sample, 10 epochs: mean bits per byte over the 12 held-out sets, last 70\% of tokens (dots are evaluation points; log axis), band = seed min--max, 5 seeds; inset: the whole run. The number at each line end is the final value.}
\label{fig:ninecurves}
\end{figure}

Figures~\ref{fig:corporacurves} and~\ref{fig:ninecurves} show the held-out loss during the 10-epoch runs.

\clearpage
\section{Training details}\label{sec:training}
Every comparison trains the same Llama-style model: 12 layers, hidden size 768 and 12 attention heads, with 85.0M parameters without the input and output embeddings and \ModelParamsM{} in all, and the same byte-level byte-pair-encoding (BPE) tokenizer with a vocabulary of 32,000.

We report bits per byte: the loss summed over the predicted tokens of a held-out set, divided by the number of bytes those tokens cover. Each document is read in one window of 1,024 tokens, so longer documents (news and Wikipedia) are scored on their first 1,024 tokens only. Table~\ref{tab:hparams} lists the training settings.

\begin{table}[!htbp]
\centering\footnotesize
\resizebox{\linewidth}{!}{\begin{tabular}{ll}
\toprule
setting & value \\
\midrule
architecture & Llama-style decoder, 12 layers, hidden 768, 12 heads, feed-forward 2{,}048 \\
parameters & 85.0M without embeddings, 134.1M in all \\
vocabulary & 32{,}000, byte-level BPE \\
context length & 1{,}024 \\
tokens per step & 65{,}536 (batch 32 $\times$ gradient accumulation 2) \\
optimizer & AdamW, weight decay 0.1, $\beta_2$ 0.95 \\
$\beta_1$ & cycled with the learning rate: 0.95 $\to$ 0.85 over warm-up, back to 0.95 by the end \\
learning rate & one cycle: $2.4\times10^{-5}$ $\to$ peak $6\times10^{-4}$ over the first 2\% of steps, cosine decay to $2.4\times10^{-9}$ \\
gradient clipping & global norm 1.0 \\
precision & bf16 autocast, torch.compile \\
data order & packed, non-overlapping 1{,}024-token chunks, each read once per epoch, reshuffled every epoch \\
passes & 1 epoch and 10 epochs, separate runs (each with its own schedule) \\
\bottomrule
\end{tabular}
}
\caption{Training settings, the same for every run.}
\label{tab:hparams}
\end{table}

\begin{table}[!htbp]
\centering\footnotesize
\resizebox{\linewidth}{!}{\begin{tabular}{llrr}
\toprule
held-out set & source & documents & bytes \\
\midrule
exam\_hau & AfriMMLU test questions with their choices (IrokoBench) & 493 & 125{,}508 \\
exam\_ibo & AfriMMLU test questions with their choices (IrokoBench) & 495 & 133{,}575 \\
exam\_yor & AfriMMLU test questions with their choices (IrokoBench) & 491 & 161{,}417 \\
flores\_hau & FLORES-200 passages, from the Belebele test split & 488 & 250{,}361 \\
flores\_ibo & FLORES-200 passages, from the Belebele test split & 488 & 279{,}526 \\
flores\_yor & FLORES-200 passages, from the Belebele test split & 488 & 296{,}417 \\
news\_hau & MasakhaNEWS test split, headline and text & 499 & 1{,}379{,}858 \\
news\_ibo & MasakhaNEWS test split, headline and text & 389 & 913{,}768 \\
news\_yor & MasakhaNEWS test split, headline and text & 411 & 1{,}046{,}127 \\
wiki\_hau & Wikipedia (20231101 dump), random articles & 498 & 836{,}143 \\
wiki\_ibo & Wikipedia (20231101 dump), random articles & 500 & 1{,}276{,}744 \\
wiki\_yor & Wikipedia (20231101 dump), random articles & 459 & 206{,}345 \\
\bottomrule
\end{tabular}
}
\caption{The 12 held-out sets: source, documents and bytes of text. \src{\texttt{corpus/heldout.py}, \texttt{results/official/heldout\_bytes.json}}}
\label{tab:heldout}
\end{table}

\begin{table}[!htbp]
\centering\footnotesize
\begin{tabular}{lrrrrrr}
\toprule
 & \multicolumn{5}{c}{documents sharing a 13-word sequence with} & held-out \\
\cmidrule(lr){2-6}
corpus & exams & FLORES & news & Wikipedia & total & Wikipedia pages \\
\midrule
\corpusname{} (ours) & 1 & 2 & 1{,}354 & 3{,}209 & 4{,}566 & 55 \\
WURA & 0 & 0 & 2{,}087 & 2{,}332 & 4{,}419 & 12 \\
FineWeb-2 & 0 & 0 & 1{,}105 & 141 & 1{,}246 & 19 \\
MADLAD-400 noisy & 0 & 0 & 376 & 138 & 514 & -- \\
HPLT 2.0 & 0 & 0 & 380 & 143 & 523 & 27 \\
MADLAD-400 clean & 0 & 0 & 276 & 63 & 339 & -- \\
\bottomrule
\end{tabular}

\caption{Documents removed by decontamination, per corpus and held-out source (summed over the three languages).
MADLAD-400 publishes no URLs, so its Wikipedia pages cannot be matched by title.
\src{\texttt{c12\_build\_baselines.log}, \texttt{c13\_build\_baselines.log} and \texttt{c13\_build\_madlad\_clean.log} in \texttt{results/official/builds/}}}
\label{tab:overlap}
\end{table}

\clearpage
\section{Annotation codebook}\label{app:codebook}
Annotators saw one document at a time, already tagged by GlotLID as being in their language, and answered two questions with one key: is the language right, and is the text any good? The codebook they read is the following.

\begin{description}
\item[1, right language, good quality.] It is your language, and it reads like real writing by a person. Keep it.
\item[2, right language, bad quality.] It is your language, but the text is bad: very wrongly spelled text, or just boilerplate (menus, navigation, cookie notices, tags, ``click here''), or one sentence repeated over and over, or a single stray sentence with nothing around it.
\item[3, wrong language.] It is real writing, but not your language: another language, or mostly English with a few words of yours.
\item[4, not language.] Gibberish, not understandable as any language: random characters, code, numbers, broken encoding, word salad.
\end{description}

Annotators judge the document as a whole, not sentence by sentence. A few misspellings and missing diacritics are fine, since this is normal on the web. If the text is somewhat intelligible, looks like natural language and is in the right language, it is kept; a document that is mostly in the right language with an English headline or paragraph is still 1 or 2, not 3. When torn between two keys, annotators pick the more generous one, because we would rather keep a borderline document than discard real text in a language that has very little of it. Some documents are shown to more than one annotator deliberately, to measure agreement. The four keys follow the error taxonomy of \citet{kreutzer2022quality} (correct, correct but boilerplate, correct but a single word or phrase, wrong language, non-linguistic content), with the two ``correct but'' classes merged into key 2, with their instruction to be forgiving when most of the text is in the correct language.

\begin{figure}[!htbp]
\centering
\setlength{\fboxsep}{0pt}\fbox{\includegraphics[width=0.97\linewidth]{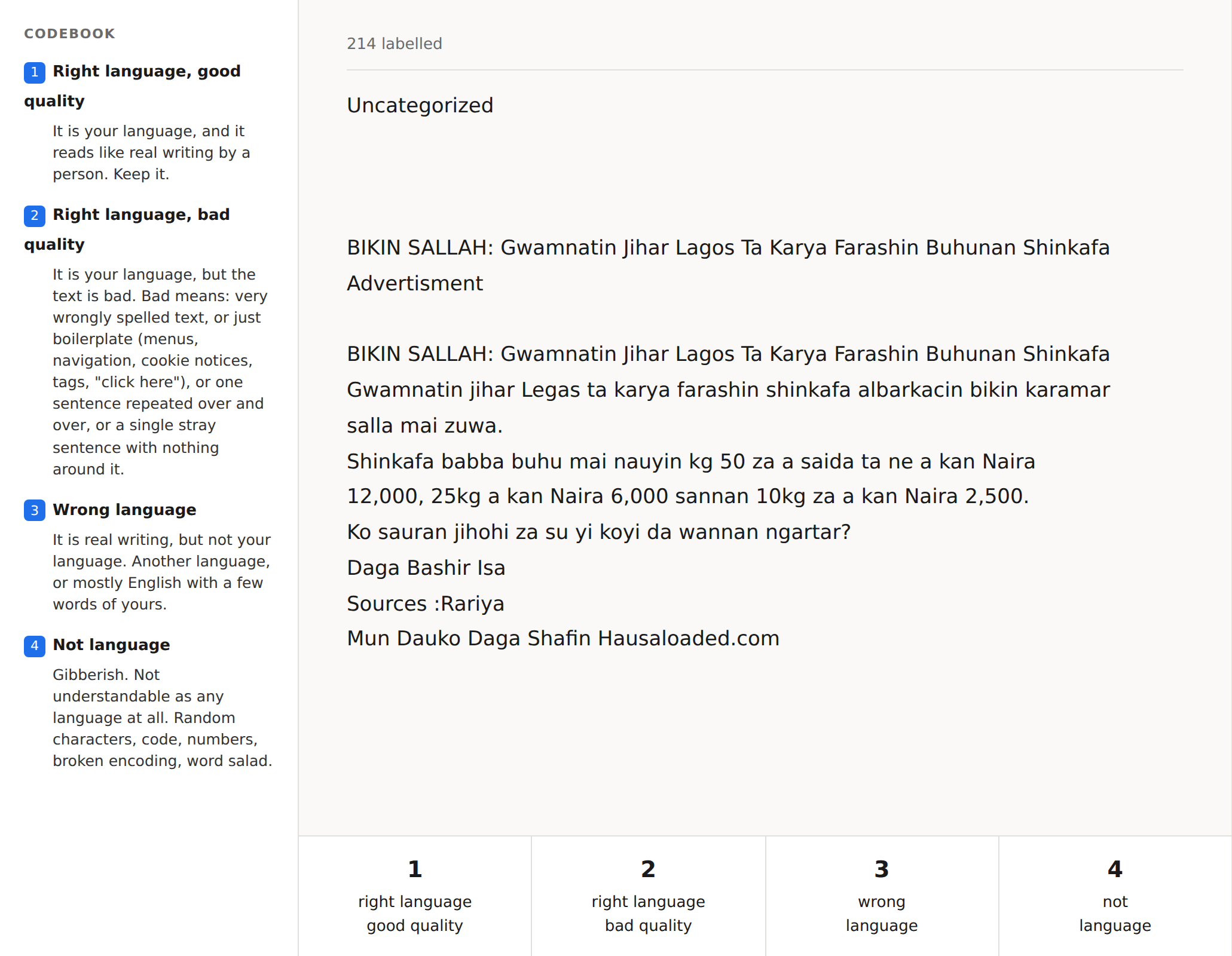}}
\caption{The annotation tool on a desktop screen, with a Hausa news document; the codebook wording is as shown to annotators.}
\label{fig:annotui}
\end{figure}

Figure~\ref{fig:annotui} shows the annotation tool as annotators saw it on a desktop screen: the codebook on the left, the document in the middle, and the four keys below it.

\clearpage
\section{Processing steps compared with earlier corpora}\label{app:steps}
Table~\ref{tab:steps} compares the processing steps of \corpusname{} with those of seven earlier web-text corpora: Pile-CC (the Common Crawl part of the Pile; \citealp{gao2020pile}), CCNet \citep{wenzek2020ccnet}, FineWeb \citep{penedo2024fineweb}, FineWeb-2 \citep{penedo2025fineweb2}, MADLAD-400 \citep{kudugunta2023madlad}, HPLT 2.0 \citep{burchell2025hplt} and WURA \citep{oladipo2023wura}. We filled each row from the paper of the work. For FineWeb and FineWeb-2 we also read the dataset cards.\footnote{\url{https://huggingface.co/datasets/HuggingFaceFW/fineweb} and \url{https://huggingface.co/datasets/HuggingFaceFW/fineweb-2}, read on 1 December 2026.} A cross means that the work describes its pipeline step by step and the step is not among them. We write ``n.r.'' (not reported) where the description leaves the step open: for example, the paper of Pile-CC does not say whether its deduplication is done per snapshot.

Two steps have a check mark for \corpusname{} only: the removal of Wikipedia infrastructure pages and a quality classifier trained on human labels. The same holds for the removal of documents that overlap evaluation sets, except that FineWeb-2 does not report on it. For \corpusname{}, the manual audit is our manual screening of machine-translation sites (Section~\ref{sec:construction}). Two of our steps were tested by pretraining runs in this paper: deduplication across snapshots and the classifier (Section~\ref{sec:ablation}).

Notes on the corpora in Table~\ref{tab:steps}. (a) Pile-CC: the Pile selects Pile-CC documents with a classifier trained to separate OpenWebText2 from Common Crawl, without human labels; it removes near-duplicate documents (MinHash) within Pile-CC, and its paper does not say whether each Common Crawl snapshot is deduplicated on its own; other parts of the Pile (not Pile-CC) were scraped by its authors. (b) CCNet: exact matching of paragraphs after normalisation (lower-casing, numbers replaced by a placeholder, punctuation and accent marks removed), across the web pages of one snapshot. (c) FineWeb: near-duplicate removal (MinHash) within each snapshot, each snapshot on its own; FineWeb-Edu adds a classifier trained on annotations by a language model. (d) FineWeb-2: near-duplicate removal (MinHash) over all snapshots together, for each language separately; its authors audited three lower-resource languages by hand to measure how much a word-list filter on language improves precision. (e) MADLAD-400: deduplication of lines across documents; its authors audited samples of the data by hand and designed filters from what they found, and the clean version is the data with these filters applied, while the noisy version is the data before them. (f) HPLT 2.0: near-duplicate removal (MinHash) within each crawl, not across crawls; text that is likely machine-translated is removed by searching the HTML of the page for tags and attributes that indicate it. (g) WURA: no language-identification tool is named, and documents are filtered by stop words; deduplication by URL only; the manual audit of mC4 web pages done by the WURA authors themselves notes that some websites translate their content with online translation tools, and no processing step is aimed at removing them.

\newcommand{\yes}{\ding{51}}\newcommand{\no}{\ding{55}}\newcommand{\nr}{n.r.}\newcommand{\na}{--}
\newcommand{\rot}[1]{\rotatebox{90}{\parbox{3.6cm}{\raggedright #1}}}
\begin{table}[!htbp]
\centering\footnotesize
\setlength{\tabcolsep}{4.5pt}
\begin{tabular}{lcccccccccccc}
\toprule
 & \rot{language identification} & \rot{repeated lines or paragraphs removed across pages} & \rot{rule-based quality filters} & \rot{stop-word rule} & \rot{step against machine-translated pages} & \rot{Wikipedia infrastructure pages removed} & \rot{near-duplicate removal} & \rot{near-duplicate removal across all snapshots} & \rot{own crawl} & \rot{manual audit of web pages that changes the corpus} & \rot{quality classifier trained on human labels} & \rot{overlap with evaluation sets removed} \\
\midrule
Pile-CC$^{a}$ & \yes & \no & \no & \no & \no & \no & \yes & \nr & \no & \no & \no & \no \\
CCNet$^{b}$ & \yes & \yes & \no & \no & \no & \no & \no & \na & \no & \no & \no & \no \\
FineWeb$^{c}$ & \yes & \no & \yes & \yes & \no & \no & \yes & \no & \no & \no & \no & \no \\
FineWeb-2$^{d}$ & \yes & \no & \yes & \yes & \no & \no & \yes & \yes & \no & \yes & \no & \nr \\
MADLAD-400 clean$^{e}$ & \yes & \yes & \yes & \no & \no & \no & \no & \na & \no & \yes & \no & \no \\
HPLT 2.0 cleaned$^{f}$ & \yes & \no & \yes & \nr & \yes & \no & \yes & \no & \no & \no & \no & \no \\
WURA$^{g}$ & \no & \no & \yes & \yes & \no & \no & \no & \na & \yes & \yes & \no & \no \\
\midrule
\corpusname{} & \yes & \yes & \yes & \yes & \yes & \yes & \yes & \yes & \yes & \yes & \yes & \yes \\
\bottomrule
\end{tabular}
\caption{Processing steps of \corpusname{} and of seven earlier corpora, as each work describes them. \yes: described in the paper or dataset card of the work (only for the stop-word rule of FineWeb: shown in its released pipeline code, the only code we read); \no: not among the steps the work describes; n.r.: not reported; \na: does not apply, because the work has no near-duplicate removal. The notes a to g are in the text above the table.}
\label{tab:steps}
\end{table}

\FloatBarrier
\section{Re-crawl hosts}\label{app:recrawl}
Table~\ref{tab:recrawlhosts} lists the 38 hosts of the re-crawl that have documents in the released corpus. We counted their documents and tokens on the release itself: \RecipeRecrawlDocs{} documents and 21{,}495{,}770 tokens in all (Table~\ref{tab:funnel}). A host is the full host name, so labarai.amsoshi.com and amsoshi.com are counted separately. The five largest hosts hold 58.6\% of the re-crawl tokens, and the 14 hosts with at least 1\% of the tokens hold 93.2\%; the fifteenth, asa.ooduarere.com, holds 0.95\%.

\begin{table}[!htbp]
\centering\footnotesize
\begin{tabular}{llrrr}
\toprule
host & main language & documents & tokens & \% of tokens \\
\midrule
hausa.leadership.ng & Hausa & 8{,}667 & 3{,}794{,}715 & 17.7 \\
aminiya.ng & Hausa & 6{,}609 & 2{,}720{,}444 & 12.7 \\
hausatv.com & Hausa & 9{,}249 & 2{,}430{,}024 & 11.3 \\
indaranka.com & Hausa & 6{,}822 & 2{,}298{,}678 & 10.7 \\
hausa.legit.ng & Hausa & 3{,}284 & 1{,}358{,}853 & 6.3 \\
amsoshi.com & Hausa & 633 & 1{,}312{,}420 & 6.1 \\
alfijirnews.com & Hausa & 2{,}883 & 1{,}281{,}086 & 6.0 \\
hausa.arewaagenda.com & Hausa & 3{,}954 & 1{,}256{,}344 & 5.8 \\
lawandmore.com.ng & Igbo & 520 & 1{,}207{,}768 & 5.6 \\
gtrhausa.com.ng & Hausa & 1{,}494 & 607{,}007 & 2.8 \\
labarai.amsoshi.com & Hausa & 1{,}621 & 587{,}908 & 2.7 \\
androidpols.com.ng & Hausa & 840 & 537{,}563 & 2.5 \\
dabofm.com & Hausa & 1{,}641 & 397{,}593 & 1.8 \\
iweirohinapere.com & Yor\`ub\'a & 1{,}032 & 245{,}787 & 1.1 \\
asa.ooduarere.com & Yor\`ub\'a & 866 & 205{,}192 & 1.0 \\
iroyinowuro.com.ng & Yor\`ub\'a & 545 & 191{,}948 & 0.9 \\
imewemmewe.com & Igbo & 692 & 160{,}487 & 0.7 \\
gtahausa.com & Hausa & 319 & 128{,}970 & 0.6 \\
ana-kids.net & Hausa & 340 & 106{,}156 & 0.5 \\
hausa.naijanews.com & Hausa & 603 & 97{,}788 & 0.5 \\
boseri.com.ng & Yor\`ub\'a & 278 & 94{,}242 & 0.4 \\
bakandamiya.com & Hausa & 20 & 92{,}831 & 0.4 \\
hausamini.com.ng & Hausa & 646 & 87{,}126 & 0.4 \\
freedomradionig.com & Hausa & 326 & 58{,}354 & 0.3 \\
ig.globalvoices.org & Igbo & 19 & 42{,}604 & 0.2 \\
labaranyau.com & Hausa & 40 & 36{,}272 & 0.2 \\
danmasaniradio.com & Hausa & 169 & 34{,}253 & 0.2 \\
idongari.com & Hausa & 159 & 27{,}426 & 0.1 \\
hymnslab.com & Yor\`ub\'a & 57 & 25{,}589 & 0.1 \\
grace-and-truth.net & Hausa & 17 & 19{,}699 & 0.1 \\
dalafmkano.com & Hausa & 31 & 14{,}218 & 0.1 \\
lafiyata.com.ng & Hausa & 5 & 12{,}870 & 0.1 \\
albarkaradio.com & Hausa & 26 & 12{,}751 & 0.1 \\
aksammedia.com.ng & Hausa & 22 & 6{,}389 & 0.0 \\
hausa.cri.cn & Hausa & 35 & 3{,}190 & 0.0 \\
kadaura24.com & Hausa & 2 & 846 & 0.0 \\
igboradio.com & Igbo & 2 & 238 & 0.0 \\
arewa.ng & Hausa & 1 & 141 & 0.0 \\
\midrule
total & & 54{,}469 & 21{,}495{,}770 & 100.0 \\
\bottomrule
\end{tabular}

\caption{The hosts of the re-crawl in the released corpus, sorted by tokens (counted with our tokenizer). The main language is the language of most of the host's documents in the release; three hosts (ana-kids.net, hymnslab.com and grace-and-truth.net) have documents in more than one of the three languages. \src{counted on the release files by \texttt{recrawl\_hosts.py}; totals as in Table~\ref{tab:funnel}}}
\label{tab:recrawlhosts}
\end{table}

\FloatBarrier
\section{Unicode form and tone marks in Yor\`ub\'a}\label{app:unicode}
We apply no Unicode normalisation to the text of the corpus. Unicode normalisation form C (NFC) is used in three places only: the keys for deduplication, the keys for the overlap with the held-out sets, and the matching of the stop-word rule, which also ignores tone marks. None of them changes the text.

Table~\ref{tab:tonemarks} reports two counts for Yor\`ub\'a: the share of words that carry a tone mark and the share of documents that are not in NFC. A word is a run of letters and combining marks. A tone mark is a grave accent, an acute accent or a macron; the dot below is not counted. A document is not in NFC when normalising it to NFC changes it. For each of the six training sets of Section~\ref{sec:comparison}, we took 30 evenly spaced chunks of 400,000 tokens, about 4\% of the training set, and dropped the documents cut at the ends of a chunk. We then ran GlotLID on each document of the sample and kept the Yor\`ub\'a ones. For the four Yor\`ub\'a held-out sets, we counted every document.

The share of words with a tone mark ranges from 3.0\% to 21.2\% in the samples of the training sets and from 9.8\% to 76.3\% in the held-out sets. The share of documents that are not in NFC is at most 12.6\% in the samples of the training sets and 70.7\% in flores\_yor. We did not test whether normalising the text changes the results.

\begin{table}[!htbp]
\centering\footnotesize
\begin{tabular}{lrrrr}
\toprule
 & documents & words & \% words with a tone mark & \% documents not in NFC \\
\midrule
\multicolumn{5}{l}{\emph{Training sets (sample)}} \\
\corpusname{} & 1{,}428 & 682{,}031 & 21.2 & 7.7 \\
WURA & 2{,}905 & 1{,}156{,}586 & 17.9 & 12.6 \\
FineWeb-2 & 1{,}805 & 1{,}153{,}674 & 6.5 & 0.0 \\
MADLAD-400 noisy & 1{,}349 & 1{,}073{,}645 & 8.9 & 8.6 \\
HPLT 2.0 & 2{,}192 & 1{,}375{,}623 & 3.0 & 0.0 \\
MADLAD-400 clean & 2{,}026 & 1{,}948{,}343 & 4.1 & 6.8 \\
\midrule
\multicolumn{5}{l}{\emph{Held-out sets (all documents)}} \\
exam\_yor & 491 & 21{,}528 & 76.3 & 1.4 \\
flores\_yor & 488 & 44{,}197 & 62.5 & 70.7 \\
news\_yor & 411 & 179{,}235 & 9.8 & 6.8 \\
wiki\_yor & 459 & 28{,}929 & 46.5 & 0.0 \\
\bottomrule
\end{tabular}
\caption{Yor\`ub\'a tone marks and Unicode form in the training sets of Section~\ref{sec:comparison} (Yor\`ub\'a documents of the sample) and in the four Yor\`ub\'a held-out sets.}
\label{tab:tonemarks}
\end{table}

\FloatBarrier
\section{Compute}\label{app:compute}
The paper reports 98 pretraining runs. The deduplication ablation has 18 (three versions, 3 seeds, 1 and 10 epochs). The comparison of our classifier with a random sample has 20 (two versions, 5 seeds, 1 and 10 epochs), and the comparison of the six corpora has 60 (5 seeds, 1 and 10 epochs). Each run ran on a single GPU. A ten-epoch run of the six-corpus comparison reads 2.904 billion tokens and took about 134 minutes on one NVIDIA H100. We did not record the compute of every run. We estimate the total compute of the 98 runs at about 125 GPU-hours: together they read 162.1 billion tokens, counting every epoch, at the speed of the run above.

\end{document}